# E-SDS: Energy-Guided Score Distillation Sampling for Realistic Text-to-3D Synthesis

Jaeeun Ko Uchae Jun Jiwoo Kang[*]

Sookmyung Women's University
100, Cheongpa-ro 47-gil, Yongsan-gu, Seoul 04310, Republic of Korea

rhwodms1223@sookmyung.ac.kr, wjsdbco@sookmyung.ac.kr
jwkang@sookmyung.ac.kr

**Abstract**

Text-to-3D generation via Score Distillation Sampling (SDS) leverages pretrained 2D diffusion priors, but often yields over-smoothed and view-inconsistent geometry due to per-view optimization and weak structural regularization. We propose Energy-Guided Score Distillation Sampling (E-SDS), which augments SDS with a viewpoint-aligned energy critic learned within the pretrained VAE of a latent diffusion model. The critic is trained with a viewpoint-aligned real sampling scheme: for each rendered viewpoint, we draw diffusion-sampled reference images conditioned on matched view descriptors, mitigating the canonical front-view bias of text-to-image priors. To provide feature-space feedback compatible with latent-SDS optimization, we fine-tune only the VAE decoder and define a multi-scale Perceptual Alignment Energy (PAE) that aligns encoder and decoder activations, unifying pixel reconstruction and deep feature consistency without external supervision. Experiments on DreamFusion gallery and Objaverse prompts demonstrate the superiority of our method, showing that E-SDS achieves higher CLIP similarity and lower FID than state-of-the-art methods. Extensive user studies further confirm that these metric gains translate to improved perceived 3D coherence and photorealism.

**Keywords.** Text-to-3D Generation · Score Distillation Sampling · Energy-guided SDS · View-aligned Discriminator · Perceptual Alignment

## 1 Introduction

Text-to-3D generation is a pivotal technology in computer vision and graphics, facilitating applications in content creation, virtual reality, and digital asset generation. Recent progress has been driven by the advent of Score Distillation Sampling (SDS) [1], which transfers knowledge from pretrained 2D diffusion models to 3D representations. SDS-based approaches, such as DreamFusion [1], can synthesize 3D geometry from text prompts by distilling gradients from text-to-image diffusion models.

Recent efforts improve SDS through coarse-to-fine refinement [2], geometry-appearance disentanglement [3], deterministic sampling [4], and improved distillation objectives or sampling dynamics [5–7].

However, transferring 2D diffusion priors into a single coherent 3D field remains challenging, and current methods still suffer from fundamental limitations. From an optimization perspective, SDS distills gradients from a frozen diffusion denoiser at noisy latents for each rendered view, but it does not explicitly constrain the distribution of clean multi-view renderings produced by a single shared 3D field. As a result, degenerate 3D configurations can match the per-view diffusion guidance yet fail to be jointly satisfied across viewpoints, producing Janus artifacts and unstable transition views. Although diffusion priors are powerful for generating high-quality photorealistic 2D images, their realism is not fully preserved when transferred to the 3D optimization stage, leading to degraded structural plausibility and spatial coherence [4, 5]. In addition, many SDS pipelines still rely on low-level image-space penalties or reconstruction-based energies, which correlate poorly with perceptual similarity and often encourage over-smoothed reconstructions, degrading fine details and feature coherence [8–10]. These limitations are clearly illustrated in Fig. 1. In detail, Fig. 1(a) shows photorealistic 2D images from a pretrained text-to-image diffusion model, while Fig. 1(b) shows a 3D reconstruction from a recent SDS-based method, *i.e.*, IT3D [11], which can exhibit abstract and structurally implausible geometry even under the same text prompt and diffusion prior. This discrepancy suggests that per-view diffusion guidance alone is insufficient to regularize 3D structure, motivating an explicitly learned, view-aligned energy critic that provides continuous feedback during 3D optimization [12–14]. A complementary signal that evaluates view realism in a shared feature space and is trained to be informative for side and back views is therefore critical to translate strong 2D priors into globally coherent 3D assets.

[*]Corresponding author. ORCID 0000-0001-7622-0817.

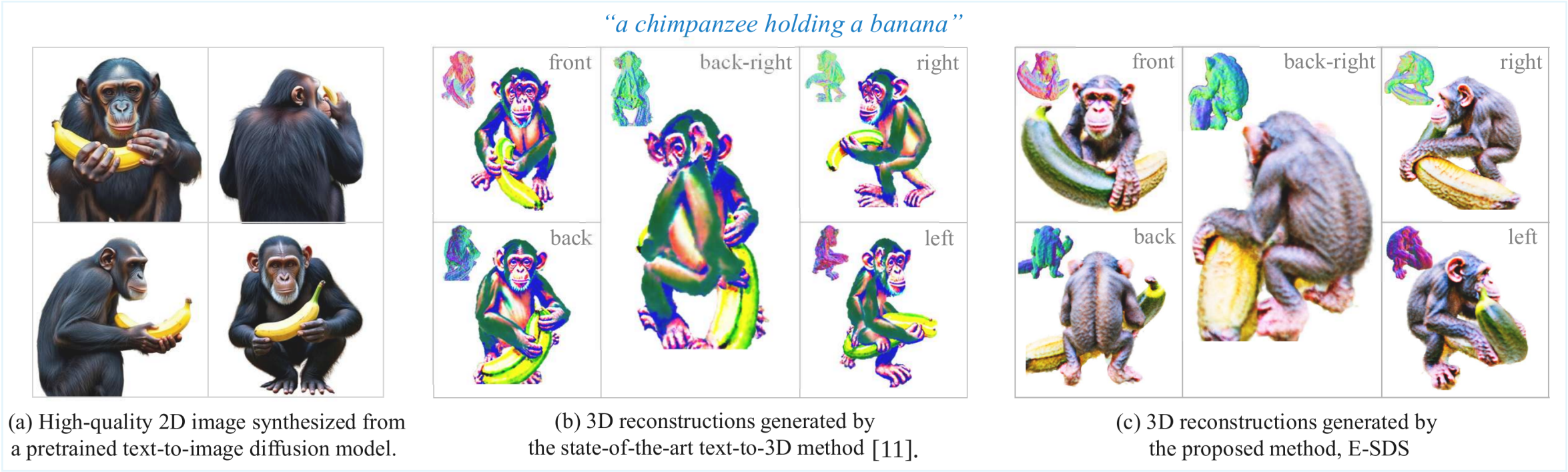

**Figure 1:** Comparison between the standard 2D diffusion outputs and 3D reconstructions from existing SDS-based methods. (a) High-quality 2D images synthesized from a pretrained text-to-image diffusion model. (b) 3D reconstructions generated by the state-of-the-art text-to-3D generation method [11] using the identical text prompts and diffusion prior, resulting in abstract and structurally unrealistic geometry (*e.g.*, a monkey with two arms on one side), representing a Janus artifact. (c) Our proposed method produces geometrically consistent and photorealistic 3D objects. This discrepancy highlights the fundamental limitation of current SDS-based approaches, where strong 2D priors fail to translate into faithful 3D representations.

To address these limitations, we propose Energy-Guided Score Distillation Sampling (E-SDS), a novel framework that integrates energy-based adversarial learning into SDS optimization. Specifically, E-SDS derives feature-space feedback from the VAE hierarchy of the pretrained latent diffusion [15], enabling multi-scale structural regularization that is difficult to achieve with pixel-space losses alone [8–10]. While SDS provides score-based gradients through the frozen diffusion denoiser at noisy latents, our critic supplies a complementary multi-scale energy gradient on clean renderings through the same VAE feature hierarchy, making it naturally compatible with latent-SDS optimization. Unlike recent SDS variants that refine the distillation objective or sampling dynamics within diffusion guidance [4, 5, 16], E-SDS introduces an energy-based adversarial regularizer, where a VAE-based energy critic provides a continuous energy landscape for view-wise refinement. Because latent-SDS guidance depends only on the frozen denoiser (*i.e.*, UNet) and VAE encoder, we fine-tune the VAE decoder to learn an additional energy on clean renderings, leaving SDS guidance unchanged while providing a drop-in structural regularizer without external 3D supervision. To make this energy signal well-posed across viewpoints and to mitigate canonical front-view bias of text-to-image priors, we train the critic with a viewpoint-aligned real sampling scheme, where real samples are generated from the same frozen diffusion model conditioned on discrete view descriptors.

Building on this feature-space feedback, we introduce Perceptual Alignment Energy (PAE), which explicitly aligns multi-scale encoder and decoder activations to ensure geometric fidelity. PAE leverages this pretrained VAE hierarchy to preserve structural integrity without external supervision. Although the energy is computed per rendered view, all views are produced from a single shared 3D field, and thus minimizing the expected energy over a viewpoint distribution couples gradients across viewpoints during optimization. In practice, geometrically inconsistent 3D solutions (*e.g.*, multi-faced geometry) cannot simultaneously yield low-energy projections for all viewpoints, and they tend to reveal structural anomalies or texture discontinuities at transition viewpoints, as illustrated by the back-right view in Fig. 1(b). Moreover, our critic is trained on viewpoint-aligned diffusion samples, so each rendered view is evaluated against a matched viewpoint-conditioned real distribution, making the energy signal informative for non-frontal views and encouraging convergence to globally coherent 3D geometry. In short, our contributions are:

- We propose Energy-Guided Score Distillation Sampling (E-SDS), an energy-augmented SDS framework that learns a per-prompt adapted energy critic inside the pretrained diffusion VAE by fine-tuning only its decoder, providing clean-image and multi-scale gradients without training an extra discriminator network.
- We introduce viewpoint-aligned diffusion references as real samples by conditioning the same frozen text-to-image diffusion model on discretized view descriptors, which mitigates canonical front-view bias and makes adversarial feedback informative for side and back views.
- We propose Perceptual Alignment Energy (PAE), a unified multi-scale encoder-decoder feature alignment energy within the diffusion VAE that generalizes pixel reconstruction and yields stronger structural regularization than pixel-only or external perceptual losses.
- We provide a theoretical analysis that connects view-aligned energy minimization to controlling the prevalence of high-energy views, supporting the role of the critic in promoting view-consistent solutions.

Extensive experiments demonstrate that E-SDS consistently improves photorealism and view-consistent geometry over recent SDS-based baselines.

# 2 Related Works

## 2.1 Text-to-3D Generation Approaches.

Text-to-3D generation has evolved from traditional 3D reconstruction methods, such as voxel-based [17] and point-cloud-based models [18], to more expressive neural rendering frameworks. The introduction of Neural Radiance Fields (NeRF) [19] enabled high-fidelity volumetric rendering from posed images, with extensions like PixelNeRF [20] and MVSNeRF [21] improving generalization across scenes. However, these methods typically require multi-view supervision, limiting their applicability to text-driven 3D synthesis. To address this, generative approaches such as GANs [22] and diffusion models [23, 24] have been explored. GAN-based models like GRAF [25] and pi-GAN [26] introduced implicit 3D representations but often suffer from mode collapse and limited diversity. Diffusion models now dominate for modeling complex distributions. Early CLIP-guided methods [27, 28] demonstrated 3D generation from text but struggled with blurriness due to direct optimization in 3D space. The introduction of Score Distillation Sampling (SDS) in DreamFusion [1] marked a turning point by enabling 3D optimization using 2D diffusion priors. Successors such as Magic3D [2], Fantasia3D [3], ProlificDreamer [5], Consistent3D [4], IT3D [11], JointDreamer [6], and DreamDPO [7] improved rendering quality and consistency by refining sampling or introducing additional regularization. Nevertheless, these methods still suffer from over-smoothing, view inconsistency, and strong dependence on diffusion priors. More recent studies have explored complementary directions for improving multi-view consistency, fidelity, and controllability in 3D generation. ConsDreamer [29] and HiFi3D [30] focus on improving multi-view consistency and high-fidelity generation by strengthening the multi-view guidance provided during 3D synthesis. Efficient Text-Guided 3D-Aware Generation with Score Distillation on 3D Distribution [31] further explores score distillation over a 3D-aware distribution, while DreamMesh [32] performs text-guided generation using an explicit mesh representation with joint geometry and texture optimization. VP3D [33] introduces additional visual conditioning to improve the guidance and controllability of text-to-3D generation. UniCross3D [34] promotes consistent single-image 3D generation through cross-view latent regularization and cross-domain alignment of color and normal maps. A view-adaptive renderer [35] reconciles inconsistent synthesized views using view-specific renderers and shared features. These approaches mainly improve the diffusion guidance, conditioning, or 3D representation used for generation. In parallel with these research directions, our work focuses on a different aspect of 3D optimization by integrating energy-based adversarial learning into the SDS pipeline. Specifically, we introduce a viewpoint-aligned VAE-based energy critic that directly regularizes clean rendered views through multi-scale feature-level structural constraints, improving geometric plausibility and perceptual realism without modifying the pretrained diffusion denoiser.

## 2.2 Adversarial Learning in Generative Models.

Generative Adversarial Networks (GANs) [22] have enabled impressive progress in image synthesis through adversarial training, with models like StyleGAN [36, 37] and BigGAN [38] achieving high-quality and diverse outputs. However, GANs often face instability and mode collapse, especially in complex domains such as 3D generation [39, 40].

Diffusion models [23, 24] have emerged as a robust alternative, particularly in text-to-image synthesis [15]. In the 3D domain, DreamFusion [1] introduced Score Distillation Sampling (SDS), enabling optimization of NeRF-based representations using pretrained 2D diffusion models. Although SDS-based approaches [4, 5, 16] produce compelling results, they lack explicit regularization for structural consistency and often rely heavily on pixel-space losses, leading to geometric artifacts and over-smoothed outputs. To address such limitations, recent studies have attempted to incorporate adversarial learning into diffusion frameworks. For example, Diffusion-GAN [41] combines diffusion models with GAN-style discriminators to refine image quality. However, Diffusion-GAN still requires training an additional discriminator and inherits common adversarial issues (*e.g.*, training instability and potential mode collapse). Moreover, it is formulated for 2D image synthesis and does not address the multi-view coupling required for 3D generation.

Generative Adversarial Diffusion (GAD) [42] integrates adversarial feedback into latent diffusion denoising using a shared U-Net for generation and discrimination.

Similarly, IT3D [11] incorporates adversarial refinement for text-to-3D generation. However, adversarial feedback can be limited when the reference distribution is imperfect or provides insufficient viewpoint coverage, making it vulnerable to view-specific texture shortcuts and leaving a gap to the underlying 2D diffusion prior.

Our method differs by embedding an *energy-based discriminator* into the SDS pipeline for 3D generation. Instead of a simple real-or-fake classifier, we use a specialized energy function derived from VAE reconstruction in latent diffusion. This formulation evaluates structural fidelity and aligns multi-scale features, guiding SDS optimization without modifying the diffusion model itself. This latent-space adversarial mechanism enables improved geometric coherence and perceptual quality in synthesized 3D shapes.

### 2.3 Loss Functions in Generative Models

Loss functions are fundamental to generative modeling, directly impacting output fidelity and structural consistency. Early models mainly used pixel-level losses, such as Mean Squared Error (MSE), which provide dense supervision but often produce blurry or over-smoothed results [43]. This issue is amplified in SDS-based text-to-3D generation [1] due to the lack of explicit structural awareness. To address this, perceptual losses like LPIPS [9] and VGG feature losses [8] have been widely adopted. They compare high-level features from pretrained networks to align better with human perception. Feature-space regularization methods, such as discriminator feature matching [44], improve realism in GANs. However, these methods are less adaptable in generative scenarios without supervision, as they often rely on external networks or explicit ground-truth references. Energy-based models [40] provide a self-contained approach, with the discriminator assessing sample quality via reconstruction error rather than binary classification. Energy-Based GAN (EBGAN) [12] replaces the discriminator with an autoencoder, forming an energy landscape over the data space.

Our method advances this direction by introducing *Perceptual Alignment Energy*, a multi-scale feature alignment loss within the VAE of the latent diffusion model. In contrast to previous losses that depend on external supervision or fixed reference samples, our approach achieves self-guided alignment between encoder and decoder activations. This internal consistency mechanism enhances perceptual realism and geometric plausibility without requiring additional networks or annotations.

## 3 Methodology

### 3.1 Framework Overview

We aim to generate high-quality 3D representations from text prompts by building on the Score Distillation Sampling (SDS) framework [1], which transfers 2D generative priors from a pretrained text-to-image diffusion model into a 3D scene via self-supervised optimization. Fig. 2 provides an overview of the proposed E-SDS framework. In this setting, a NeRF-based representation acts as the 3D generator, producing a set of rendered multi-view images:

$$\mathcal{I} = \{I_v\}_{v=1}^{V}, \tag{1}$$

where each $I_v$ is a 2D rendering from one of $V$ camera viewpoints. These images are encoded into the latent space of a pretrained Latent Diffusion Model (LDM) [15], where the diffusion denoiser (*i.e.*, UNet) and the VAE encoder are kept fixed for SDS guidance. The SDS loss is computed via denoising score matching between noisy latent codes and diffusion gradients.

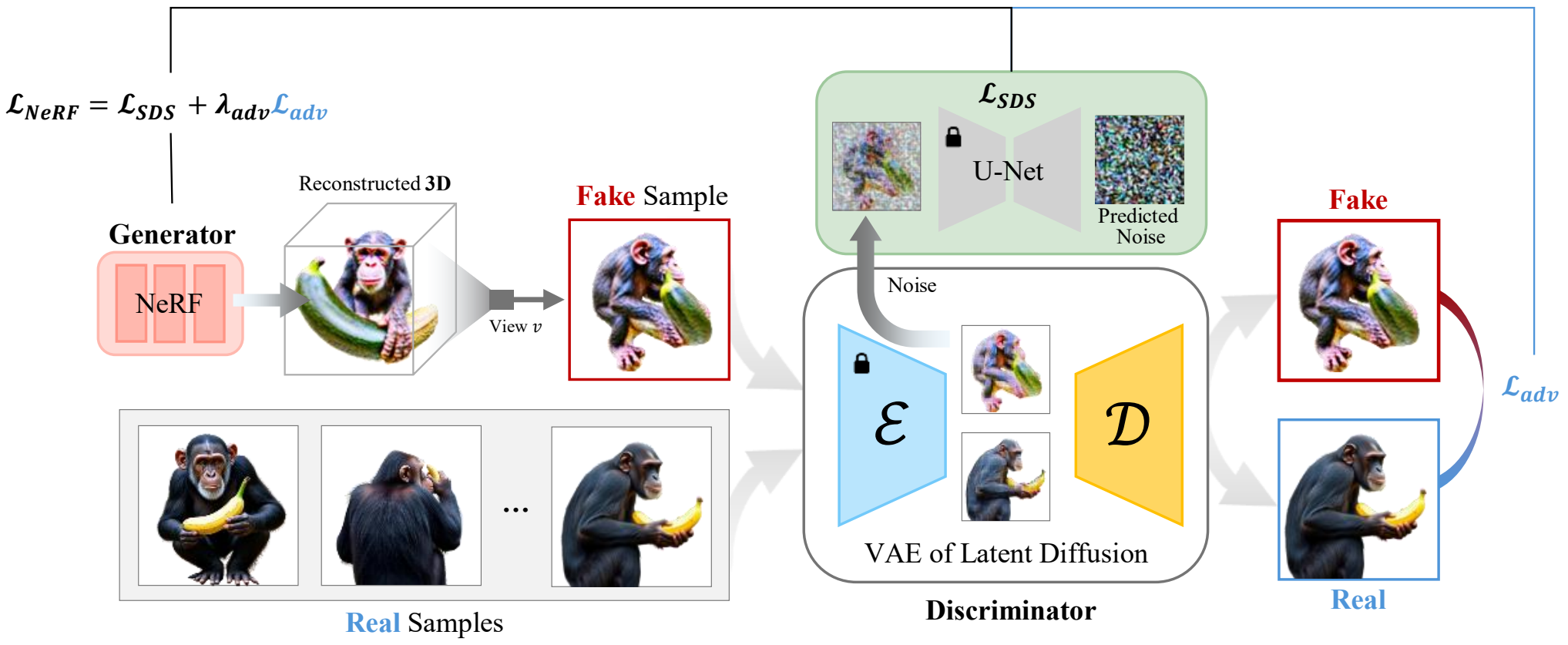

**Figure 2:** Overview of Energy-Guided Score Distillation Sampling (E-SDS) framework.

In standard SDS-based methods [1, 2], the NeRF parameters are optimized solely by minimizing the SDS loss:

$$\mathcal{L}_{\mathrm{NeRF}} = \mathcal{L}_{\mathrm{SDS}}, \tag{2}$$

where $\mathcal{L}_{\mathrm{SDS}}$ ensures rendered views align with the diffusion model's generative prior. However, SDS lacks explicit structural constraints, leading to view-inconsistent or overly smooth geometry. To address these issues, we propose an energy-guided adversarial training framework. The framework introduces a VAE-based energy critic that evaluates each rendered view with a unified multi-scale energy defined in the diffusion VAE feature hierarchy.

To preserve the stability of the pretrained SDS pipeline, we design the discriminator using the pretrained VAE of the LDM: the encoder $\mathrm{Enc}(\cdot)$ remains frozen while the decoder $\mathrm{Dec}(\cdot)$ is fine-tuned during training. This enables adversarial supervision without retraining the diffusion denoiser used by SDS, while adding only a lightweight decoder fine-tuning for the energy critic. Following the standard SDS setting, this optimization is performed independently for each text prompt; we initialize the energy critic from the pretrained LDM VAE for each run and only adapt its decoder jointly with the NeRF. Our final training objective augments the SDS loss with an adversarial loss derived from the energy-based GAN formulation:

$$\mathcal{L}_{\mathrm{NeRF}} = \mathcal{L}_{\mathrm{SDS}} + \lambda_{\mathrm{adv}} \, \mathcal{L}_{\mathrm{adv}}, \tag{3}$$

where $\mathcal{L}_{\mathrm{adv}}$ prompts the NeRF generator to produce low-energy and structurally plausible output, while $\lambda_{\mathrm{adv}}$ balances the adversarial term. Unless otherwise specified, we set $\lambda_{\mathrm{adv}} = 0.1$ in our experiments. A sensitivity analysis of this balancing parameter is provided in Sec. 4.7. Also, the adversarial loss is derived from a discriminator that incorporates both image-level and multi-scale perceptual alignment energies, as detailed in Secs. 3.3 and 3.4. The theoretical analysis of Eq. (3) is provided in Sec. 3.5.

## 3.2 Preliminaries

We optimize a NeRF generator $G_\theta$ using Score Distillation Sampling (SDS) [1], where $\theta$ denotes the learnable NeRF parameters. Given a camera viewpoint $v$, the generator renders an image $I_v = G_\theta(v)$. We then obtain its latent code $z_v = \mathrm{Enc}(I_v)$ using the frozen VAE encoder of a pretrained Latent Diffusion Model (LDM) [15], and compute SDS guidance using the fixed diffusion denoiser (*i.e.*, UNet) in the latent space.

The SDS objective is computed in latent space to reduce computational cost while preserving perceptual quality. Concretely, we sample a diffusion timestep $t$ and Gaussian noise $\epsilon \sim \mathcal{N}(0, I)$, and construct a noisy latent $z_t$ from the clean latent $z_v$. Let $c$ denote the text condition. The latent-SDS loss is written as

$$\begin{aligned} z_t &= \sqrt{\bar{\alpha}_t}\, z_v + \sqrt{1 - \bar{\alpha}_t}\, \epsilon, \quad \epsilon \sim \mathcal{N}(0, I), \quad \hat{\epsilon} = \epsilon_{\mathrm{UNet}}(z_t, t, c), \\ \mathcal{L}_{\mathrm{SDS}} &= \mathbb{E}_{t,\epsilon}\Big[ w(t) \,\big\langle\, \mathrm{stopgrad}(\hat{\epsilon} - \epsilon),\, z_v \big\rangle \Big]. \end{aligned} \tag{4}$$

where $\bar{\alpha}_t$ is the standard diffusion noise schedule, $w(t)$ is a noise-level-dependent weighting function, and $\mathrm{stopgrad}(\cdot)$ indicates that gradients are not propagated through the frozen denoiser output. With this definition, the gradient with respect to the clean latent is $\nabla_{z_v} \mathcal{L}_{\mathrm{SDS}} = \mathbb{E}_{t,\epsilon}\big[w(t)(\hat{\epsilon} - \epsilon)\big]$, and gradients with respect to $\theta$ are obtained by backpropagating through the dependence $z_v = \mathrm{Enc}(I_v)$ and the renderer $I_v = G_\theta(v)$.

As defined in Eq. (2), the NeRF generator is optimized by minimizing the SDS loss. This objective encourages each rendered view to be consistent with the pretrained text-to-image diffusion prior, effectively distilling 2D generative knowledge into a single 3D field. However, SDS alone does not explicitly enforce global 3D structure. Because the guidance is extracted from a 2D prior on individual rendered views, degenerate 3D configurations can satisfy the per-view diffusion guidance yet remain geometrically implausible across viewpoints, often leading to over-smoothed shapes or view-inconsistent artifacts.

To address these limitations, we propose an energy-guided adversarial loss in Sec. 3.3. This refinement operates alongside SDS and provides structural regularization, resulting in sharper and more coherent 3D reconstructions.

## 3.3 Energy-Based Adversarial Training

While SDS enables self-supervised NeRF optimization using diffusion priors, it provides no explicit mechanism to penalize structurally implausible renderings that arise from geometrically inconsistent 3D fields. To address this limitation, we augment SDS with an energy-based adversarial regularizer, where a VAE-derived discriminator assigns a continuous energy to each rendered view and the NeRF is optimized to minimize this energy over the full viewpoint distribution.

### 3.3.1 VAE-Based Discriminator Design

Our energy-based discriminator is constructed using the pretrained VAE from the LDM [15]. For each rendered image $I_v$ generated by NeRF from the camera viewpoint $v$, we encode and subsequently reconstruct it using the VAE as follows:

$$z_v = \mathrm{Enc}(I_v), \quad \hat{I}_v = \mathrm{Dec}(z_v), \tag{5}$$

where the encoder $\mathrm{Enc}(\cdot)$ is kept frozen, while the decoder $\mathrm{Dec}(\cdot)$ is fine-tuned during adversarial training. The reconstruction energy is defined as

$$D(I_v) = \|I_v - \hat{I}_v\|^2, \tag{6}$$

which provides a continuous measure of the degree to which an input view lies on the learned VAE manifold. In our full model, we instantiate the energy $D(\cdot)$ as the multi-scale perceptual alignment energy $D_{\mathrm{PAE}}(\cdot)$ (Sec. 3.4), where Eq. (6) corresponds to the $l = 0$ special case.

### 3.3.2 Real vs. Generated Samples

For adversarial learning, we define the *generated* (*i.e.*, *fake*) image at viewpoint $v$ as $I_v^{\mathrm{gen}} = G_\theta(v)$, where $G_\theta$ is the NeRF-based generator. Throughout this paper, we use the term *real* to denote samples drawn from the frozen text-to-image diffusion prior, which defines the target 2D distribution for distillation, rather than photographs from a curated dataset. The *real* image $I_v^{\mathrm{real}}$ is sampled from the same frozen text-to-image diffusion model conditioned on the input prompt and the corresponding view descriptor when using view alignment. The discriminator is trained to assign lower energy to $I_v^{\mathrm{real}}$ and higher energy to $I_v^{\mathrm{gen}}$, while the generator is trained to minimize the assigned energy of its renderings.

### 3.3.3 Viewpoint-Aligned Real Sampling

A naive choice of $I_v^{\mathrm{real}}$ can be front-view dominated due to biases in standard text-to-image priors, which makes the adversarial comparison ill-posed when $I_v^{\mathrm{gen}}$ is rendered from uniformly sampled viewpoints. To remove this viewpoint-marginal mismatch, we sample a camera viewpoint $v \sim p(v)$ from the same distribution used for NeRF rendering (uniform over the discrete view buckets in our implementation), and map it to a discrete view descriptor $s(v)$ (*e.g.*, front, back, left, right, front-left, front-right, back-left, back-right). We then draw the real sample $I_v^{\mathrm{real}}$ from a view bucket generated by the frozen diffusion model conditioned on the prompt augmented with $s(v)$. This defines a target real-image mixture distribution $p_{\mathrm{real}}^{\star}(I) = \mathbb{E}_{v \sim p(v)}\big[p_{\mathrm{SD}}(I \mid \mathrm{text}, s(v))\big]$, so the discriminator is trained on the full viewpoint distribution rather than being restricted to a single canonical view.

Here, $p_{\mathrm{SD}}(I \mid \text{text}, s)$ denotes the viewpoint-conditioned marginal distribution induced by the pretrained diffusion prior. In implementation, for each prompt and each view bucket, we pre-generate *1,000* diffusion samples and reuse them throughout training as the *real* reference distribution. A sensitivity test varying the number of reference images is provided in Sec. 4.7.2.

### 3.3.4 Energy-Based Adversarial Objectives

We adopt the margin-based EBGAN formulation [12]. The discriminator objective is

$$\mathcal{L}_D = \mathbb{E}_{v \sim p(v)} \Big[ \mathbb{E}_{I_v^{\text{real}}} \big[ D(I_v^{\text{real}}) \big] + \mathbb{E}_{I_v^{\text{gen}}} \big[ \max(0,\, m - D(I_v^{\text{gen}})) \big] \Big], \tag{7}$$

where $m$ is a margin that enforces separation between distributions of real and generated samples.

We update the margin $m$ dynamically based on the average energy of generated samples at each epoch. This adaptive margin stabilizes adversarial learning by maintaining separation between real and generated energy distributions as training progresses.

The generator is guided to minimize the assigned energy:

$$\mathcal{L}_{\text{adv}} = \mathbb{E}_{v \sim p(v)} \big[ D(I_v^{\text{gen}}) \big]. \tag{8}$$

In practice, the noisy initialization of NeRF can induce unstable gradients. To stabilize early-stage training, we disable the fake term $\mathbb{E}_{I_v^{\text{gen}}} \big[ \max(0,\, m - D(I_v^{\text{gen}})) \big]$ in Eq. (7) for the first 100 iterations and enable it afterwards.

## 3.4 Perceptual Alignment Energy

In our adversarial training framework, we define a unified energy function that guides both the discriminator and the generator. Rather than relying solely on pixel-level reconstruction error, we incorporate multi-scale Perceptual Alignment Energy (PAE) that enforces alignment in multi-scale feature space.

### 3.4.1 Multi-Scale Feature Alignment

We compute this energy by comparing internal features from the encoder and decoder of the LDM's VAE. We extract features from multiple encoder-decoder block pairs indexed by $l \in \mathcal{L}$, where $\mathcal{L} = \{0, 1, \ldots, L_{\max}\}$ and $L_{\max}$ denotes the deepest layer used for comparison. Let $h_{\text{Enc}}^{(l)}(I_v)$ denote the encoder activation at layer $l$ when encoding $I_v$, and let $h_{\text{Dec}}^{(l)}(z_v)$ denote the decoder activation at the corresponding layer when decoding $z_v = \text{Enc}(I_v)$ using Eq. (5). In our implementation, $l = 0$ corresponds to pixel space, i.e., $h_{\text{Enc}}^{(0)}(I_v) = I_v$ and $h_{\text{Dec}}^{(0)}(z_v) = \hat{I}_v$. For $l > 0$, we extract features from corresponding encoder downsampling and decoder upsampling blocks at matched spatial resolutions. PAE is defined as:

$$D_{\text{PAE}}(I_v) = \frac{1}{|\mathcal{L}|} \sum_{l \in \mathcal{L}} \lambda_l \left\| \tilde{h}_{\text{Enc}}^{(l)}(I_v) - \tilde{h}_{\text{Dec}}^{(l)}(z_v) \right\|^2, \tag{9}$$

where $\tilde{h}(\cdot)$ indicates channel-wise unit normalization and $\lambda_l$ weights the contribution of each feature level. In our experiments, we set $L_{\max} = 3$, covering four levels in both the encoder and decoder. In all experiments, we use four levels, $L = 0, 1, 2, 3$, with progressively decreasing weights $\lambda_0 = 1.0$, $\lambda_1 = 0.8$, $\lambda_2 = 0.6$, and $\lambda_3 = 0.4$. This configuration balances pixel-level spatial anchoring with deeper structural alignment.

Intuitively, for images that lie on the diffusion-VAE manifold, the frozen encoder produces representations that the decoder can reconstruct with consistent multi-scale activations, whereas structurally implausible renderings often induce mismatches that persist beyond pixel space. Therefore, $D_{\text{PAE}}$ serves as a feature-space energy that penalizes both low-level artifacts and high-level structural inconsistencies. We apply channel-wise unit normalization to reduce feature-scale mismatch across layers and stabilize energy comparisons. Although $D_{\text{PAE}}(\cdot)$ is computed per image, we minimize its expectation over $v \sim p(v)$, so the regularization is applied to the full set of views rendered from the shared 3D field. PAE enables the model to balance low-level appearance cues (*e.g.*, $l = 0$, pixel reconstruction between $I_v$ and $\hat{I}_v$) and high-level structural features (*e.g.*, $l = L_{\max}$, deepest encoder-decoder blocks). A detailed analysis of the selected feature layers $\mathcal{L}$ and their corresponding weights $\lambda_l$ is provided in Sec. 4.6.5.

Eq. (6) is recovered when $\mathcal{L} = \{0\}$ and $\lambda_0 = 1$ (up to normalization), showing that pixel reconstruction is the shallowest special case of PAE.

### 3.4.2 Unified Loss Integration

$D_{\text{PAE}}(I_v)$ is directly used in both the discriminator and generator objectives introduced in Sec. 3.3. Specifically, we replace $D(I_v)$ with $D_{\text{PAE}}(I_v)$ in Eqs. (7) and (8), thereby enabling adversarial learning to capture both visual fidelity and geometric plausibility.

### 3.4.3 Decoder Fine-Tuning

To preserve the pretrained latent distribution, we freeze the VAE encoder $\text{Enc}(\cdot)$ and fine-tune only the decoder $\text{Dec}(\cdot)$. Aligning features over the viewpoint distribution $p(v)$ in the deep space of the VAE ensures that the rendered views contain structurally valid high-level semantics (*e.g.*, object parts in correct spatial relations) that are consistent with the encoder's learned prior. This effectively penalizes superficial convergence where 2D CLIP/SDS objectives are met through texture hallucination on implausible 3D geometry.

## 3.5 Theoretical Analysis of Energy-Guided SDS

### 3.5.1 Notation and View-Aligned Joint Distributions

Let $\mathcal{V}$ denote the camera viewpoint space, and let $v \sim p(v)$ be the same viewpoint distribution used to render NeRF views during training (Sec. 3.3). Let $s : \mathcal{V} \to \mathcal{S}$ be the discrete view-descriptor mapping used for view-aligned real sampling (Sec. 3.3), where $\mathcal{S}$ is a finite set (e.g., front, back, left, right, front-left, front-right, back-left, back-right). For each $s \in \mathcal{S}$, let $p_{\text{SD}}(I \mid \text{text}, s)$ denote the image distribution induced by the frozen text-to-image diffusion model conditioned on the same text prompt augmented with $s$.

We formalize the viewpoint-aligned real sampling as the following joint distribution:

$$p^{\star}_{\text{real}}(I, v) = p(v)\, p_{\text{SD}}(I \mid \text{text}, s(v)), \qquad p^{\star}_{\text{real}}(I) = \mathbb{E}_{v \sim p(v)}\big[p_{\text{SD}}(I \mid \text{text}, s(v))\big]. \tag{10}$$

The NeRF generator produces a rendered image at viewpoint $v$ as

$$I_v^{\text{gen}} = G_\theta(v), \tag{11}$$

which induces the generated joint distribution $p_\theta(I, v) = p(v)\, \delta(I - G_\theta(v))$.

The energy-based discriminator is implemented by the LDM VAE with a frozen encoder $\text{Enc}(\cdot)$ and a trainable decoder $\text{Dec}_\phi(\cdot)$ (Sec. 3.3). Throughout this analysis, we write the discriminator energy as $D_\phi(I)$, and in our full model it is instantiated as the perceptual alignment energy (PAE) from Eq. (9), namely $D_\phi(I) \equiv D_{\text{PAE}}(I; \phi)$.

### 3.5.2 View-Aligned Adversarial Learning

**Lemma 1** (View-Aligned Sampling Removes Viewpoint-Marginal Shortcuts)**.** *Under the definition of* $p^{\star}_{real}(I, v)$ *in Eq.* (10)*, the real and generated viewpoint marginals match:*

$$p^{\star}_{real}(v) = \int p^{\star}_{real}(I, v)\, dI = p(v), \qquad p_\theta(v) = \int p_\theta(I, v)\, dI = p(v). \tag{12}$$

*Consequently, any discriminator* $D_\phi$ *that attempts to separate real and generated samples using only viewpoint-frequency cues (rather than image quality) cannot exploit a viewpoint-marginal mismatch between the two sources.*

*Proof.* The first identity follows directly from integrating Eq. (10) over $I$, using $\int p_{\text{SD}}(I \mid \text{text}, s(v))\, dI = 1$. The second identity follows from the definition $p_\theta(I, v) = p(v)\, \delta(I - G_\theta(v))$ and the property $\int \delta(I - G_\theta(v))\, dI = 1$. Therefore, the two sources share the same $v$-marginal, so real-fake separation cannot be achieved solely by matching different viewpoint frequencies. $\square$

**Lemma 2** (Existence of View-Conditional EBGAN Equilibrium)**.** *Consider the margin-based EBGAN objectives used in Sec. 3.3:*

$$\mathcal{L}_D(\phi; \theta) = \mathbb{E}_{v \sim p(v)} \Big[ \mathbb{E}_{I_v^{real} \sim p_{SD}(\cdot | text, s(v))} \big[ D_\phi(I_v^{real}) \big] + \max\big(0,\, m - D_\phi(I_v^{gen})\big) \Big], \tag{13}$$

$$\mathcal{L}_{adv}(\theta; \phi) = \mathbb{E}_{v \sim p(v)} \big[ D_\phi(I_v^{gen}) \big]. \tag{14}$$

*Since* $I_v^{gen} = G_\theta(v)$ *is deterministic given* $v$*, the inner expectation over* $I_v^{gen}$ *in Eq.* (7) *can be omitted without loss of generality, yielding Eq.* (13)*. For simplicity, we analyze the objective after the warm-up stage where the fake hinge term is enabled; the early-stage schedule only affects a finite number of initial iterations and does not change the equilibrium characterization.*

*Assume that* $G_\theta$ *and* $D_\phi$ *have sufficient capacity (universal approximation on their respective domains) and that the optimization is properly regularized. Then, there exists a local Nash equilibrium* $(\theta^*_{\text{eb}}, \phi^*_{\text{eb}})$ *of the two-player game in which the discriminator minimizes* $\mathcal{L}_D(\phi; \theta)$ *and the generator minimizes* $\mathcal{L}_{adv}(\theta; \phi)$*. Moreover, at such an equilibrium, the generator is driven to produce low-energy samples for the full viewpoint distribution, in the sense that* $D_{\phi^*_{\text{eb}}}(G_{\theta^*_{\text{eb}}}(v))$ *is minimized in expectation over* $v \sim p(v)$ *under the discriminator induced by the view-aligned real distribution* $p^{\star}_{real}(I, v)$*.*

*Proof.* Define the joint variable $x = (v, I)$ with fixed marginal $v \sim p(v)$ and conditional $I \sim p_{\text{SD}}(\cdot \mid \text{text}, s(v))$ for real data, which is exactly Eq. (10). Equivalently, the game can be viewed as an energy-based adversarial objective over the image space under the mixture distribution induced by sampling $v \sim p(v)$ and drawing $I \sim p_{\text{SD}}(\cdot \mid \text{text}, s(v))$. Then the adversarial training described by Eqs. (13) and (14) is equivalent to applying a margin-based energy game on the joint space with a fixed and matched condition distribution. By Theorem 1 of [12], margin-based energy objectives admit Nash equilibria under sufficient capacity and standard regularity conditions. The view-aligned construction in Lemma 1 ensures the equilibrium is not driven by viewpoint-marginal shortcuts, so the generator is optimized to reduce the discriminator energy over the entire support of $p(v)$. $\square$

### 3.5.3 SDS Regularity and PAE Properties

**Lemma 3** (Boundedness of SDS Gradients)**.** *Let* $\mathcal{L}_{SDS}(\theta)$ *be the latent-SDS loss defined in Eq.* (4)*. In practice,* $\mathcal{L}_{SDS}(\theta)$ *is computed by sampling viewpoints* $v \sim p(v)$ *and averaging the per-view SDS losses; we suppress this expectation over* $v$ *in Eq.* (4) *for brevity.*

*For a rendered view* $I_v = G_\theta(v)$*, let* $z_v = Enc(I_v)$ *be the corresponding latent code produced by the frozen VAE encoder. For a sampled timestep* $t$ *and noise* $\epsilon \sim \mathcal{N}(0, I)$*, define the noisy latent*

$$z_t = \sqrt{\bar{\alpha}_t}\, z_v + \sqrt{1 - \bar{\alpha}_t}\, \epsilon, \tag{15}$$

*and let $\hat{\epsilon} = \epsilon_{UNet}(z_t, t, c)$ denote the frozen denoiser prediction under text condition $c$.*

*Assume that:*

$$\text{(i) } 0 \le w(t) \le w_{\max} \text{ for all sampled } t, \tag{16}$$

$$\text{(ii) the training trajectory is contained in a compact parameter set } \Theta, \tag{17}$$

$$\begin{aligned} &\text{(iii) for every } \theta \in \Theta \text{ and } v \text{ in the support of } p(v), \\ &\quad \text{the mapping } \theta \mapsto z_v = \textit{Enc}(G_\theta(v)) \text{ is differentiable and } \left\|\nabla_\theta z_v\right\| \le L_{z,\Theta}, \end{aligned} \tag{18}$$

$$\begin{aligned} &\text{(iv) all noisy latents } z_t \text{ visited during training lie in a compact latent set,} \\ &\quad \text{and on this set } \left\|\hat{\epsilon} - \epsilon\right\| \le B_{\Delta\epsilon} \text{ holds uniformly.} \end{aligned} \tag{19}$$

*(Condition (iv) is satisfied, for example, if $\epsilon_{UNet}(\cdot, t, c)$ is Lipschitz and bounded on the visited latent set and the sampled noise is effectively bounded on that set during training.)*

*Then, the SDS gradient is uniformly bounded:*

$$\left\|\nabla_\theta \mathcal{L}_{SDS}(\theta)\right\| \le C_\Theta, \qquad \forall \theta \in \Theta, \tag{20}$$

*for some constant $C_\Theta > 0$.*

*Proof.* For a single sampled view $v$, timestep $t$, and noise $\epsilon$, define the per-sample latent-SDS objective

$$\ell_{\mathrm{SDS}}(\theta; v, t, \epsilon) = w(t) \left\langle \mathrm{stopgrad}(\hat{\epsilon} - \epsilon),\, z_v \right\rangle, \qquad z_v = \mathrm{Enc}(G_\theta(v)), \tag{21}$$

where $\hat{\epsilon} = \epsilon_{\mathrm{UNet}}(z_t, t, c)$ and $\mathrm{stopgrad}(\cdot)$ blocks gradients through the frozen denoiser output.

Because $\mathrm{stopgrad}(\hat{\epsilon} - \epsilon)$ is treated as constant with respect to $z_v$, we have

$$\nabla_{z_v}\, \ell_{\mathrm{SDS}}(\theta; v, t, \epsilon) = w(t)\ \mathrm{stopgrad}(\hat{\epsilon} - \epsilon). \tag{22}$$

By assumptions (i) and (iv),

$$\left\|\nabla_{z_v}\, \ell_{\mathrm{SDS}}(\theta; v, t, \epsilon)\right\| \le w_{\max}\, B_{\Delta\epsilon}. \tag{23}$$

Applying the chain rule through $z_v = \mathrm{Enc}(G_\theta(v))$ yields

$$\nabla_\theta\, \ell_{\mathrm{SDS}}(\theta; v, t, \epsilon) = \left(\nabla_\theta z_v\right)^\top \nabla_{z_v}\, \ell_{\mathrm{SDS}}(\theta; v, t, \epsilon). \tag{24}$$

Using assumption (iii), we obtain the per-sample bound

$$\left\|\nabla_\theta\, \ell_{\mathrm{SDS}}(\theta; v, t, \epsilon)\right\| \le \left\|\nabla_\theta z_v\right\| \left\|\nabla_{z_v}\, \ell_{\mathrm{SDS}}(\theta; v, t, \epsilon)\right\| \le L_{z,\Theta}\, w_{\max}\, B_{\Delta\epsilon}. \tag{25}$$

Assuming differentiation under the expectation is valid (standard regularity condition), the full SDS gradient satisfies

$$\begin{aligned} \left\|\nabla_\theta \mathcal{L}_{\mathrm{SDS}}(\theta)\right\| = \left\|\nabla_\theta\, \mathbb{E}_{v,t,\epsilon}\left[\ell_{\mathrm{SDS}}(\theta; v, t, \epsilon)\right]\right\| &\le \mathbb{E}_{v,t,\epsilon}\left[\left\|\nabla_\theta\, \ell_{\mathrm{SDS}}(\theta; v, t, \epsilon)\right\|\right] \\ &\le L_{z,\Theta}\, w_{\max}\, B_{\Delta\epsilon}. \end{aligned} \tag{26}$$

Therefore Eq. (20) holds with $C_\Theta = L_{z,\Theta}\, w_{\max}\, B_{\Delta\epsilon}$. $\square$

**Lemma 4** (Boundedness of Adversarial Gradients)**.** *Assume that the discriminator energy $D_\phi(I)$ is differentiable and has bounded image-gradient $\|\nabla_I D_\phi(I)\| \le L_D$ for all $I$ in the training image domain. Assume also that the rendered image mapping $I_v^{gen} = G_\theta(v)$ is differentiable in $\theta$ and its Jacobian is uniformly bounded $\|\nabla_\theta G_\theta(v)\| \le L_G$ for all $v \sim p(v)$. Then the adversarial gradient is uniformly bounded:*

$$\left\|\nabla_\theta \mathcal{L}_{adv}(\theta; \phi)\right\| = \left\|\nabla_\theta \mathbb{E}_{v \sim p(v)}[D_\phi(I_v^{gen})]\right\| \le L_D\, L_G. \tag{27}$$

*Proof.* Assuming differentiation under the expectation is valid, we have

$$\nabla_\theta \mathcal{L}_{\text{adv}}(\theta;\phi) = \nabla_\theta \mathbb{E}_{v\sim p(v)}\big[D_\phi(G_\theta(v))\big] \tag{28}$$

$$= \mathbb{E}_{v\sim p(v)}\big[(\nabla_I D_\phi(I))\big|_{I=G_\theta(v)} \cdot \nabla_\theta G_\theta(v)\big]. \tag{29}$$

By Cauchy-Schwarz and the uniform bounds $\|\nabla_I D_\phi(I)\| \leq L_D$ and $\|\nabla_\theta G_\theta(v)\| \leq L_G$,

$$\big\|\nabla_\theta \mathcal{L}_{\text{adv}}(\theta;\phi)\big\| \leq \mathbb{E}_{v\sim p(v)}\Big[\big\|\nabla_I D_\phi(G_\theta(v))\big\|\,\big\|\nabla_\theta G_\theta(v)\big\|\Big] \tag{30}$$

$$\leq L_D\, L_G. \tag{31}$$

□

**Lemma 5** (PAE Nonnegativity and Zero-Energy Characterization)**.** *Let $D_{PAE}(I_v;\phi)$ be defined as in Eq. (9) with layer set $\mathcal{L} = \{0, 1, \ldots, L\}$ (in our experiments, $L = 3$). Assume $\lambda_l \geq 0$ for all $l \in \mathcal{L}$. Then for any image $I_v$,*

$$D_{PAE}(I_v;\phi) \geq 0. \tag{32}$$

*If, in addition, $\lambda_l > 0$ for all $l \in \mathcal{L}$, then $D_{PAE}(I_v;\phi) = 0$ if and only if*

$$\tilde{h}^{(l)}_{Enc}(I_v) = \tilde{h}^{(l)}_{Dec}(z_v) \qquad \forall l \in \mathcal{L}, \tag{33}$$

*where $z_v = Enc(I_v)$ and $\tilde{h}(\cdot)$ denotes the channel-wise unit normalization used in Eq. (9).*

*Proof.* Since $\lambda_l \geq 0$ for all $l \in \mathcal{L}$, Eq. (9) is a nonnegative weighted sum of squared Euclidean norms, hence $D_{\text{PAE}}(I_v;\phi) \geq 0$. If $\lambda_l > 0$ for all $l \in \mathcal{L}$, then $D_{\text{PAE}}(I_v;\phi) = 0$ holds if and only if every squared norm term is zero, which is equivalent to the normalized feature maps matching for all selected layers. □

### 3.5.4 From View-Aligned Energy Minimization to View Consistency

Although $D_\phi(\cdot)$ is evaluated per view, multi-view incoherence is inherently a 3D phenomenon. We rely on the empirical observation that Janus-type geometric inconsistencies cannot remain plausible for all camera poses; instead, they induce a non-negligible set of transition viewpoints whose projections exhibit structural breaks or texture discontinuities. Accordingly, we assume that there exist constants $\tau > 0$ and $\epsilon > 0$ such that any multi-view inconsistent solution must satisfy

$$\pi_\tau(\theta;\phi) = \mathbb{P}_{v\sim p(v)}\Big(D_\phi(G_\theta(v)) \geq \tau\Big) \geq \epsilon. \tag{34}$$

Under this detectability assumption, controlling $\pi_\tau(\theta;\phi)$ directly controls the prevalence of transition views that reveal multi-view incoherence.

We formalize view consistency in terms of the fraction of viewpoints that yield structurally implausible (high-energy) renderings under the learned discriminator energy.

**Lemma 6** (Expected Energy Controls the Fraction of High-Energy Views)**.** *Assume $D_\phi(I) \geq 0$ for all $I$. For any threshold $\tau > 0$, define the bad-view probability under the training viewpoint distribution:*

$$\pi_\tau(\theta;\phi) = \mathbb{P}_{v\sim p(v)}\Big(D_\phi(G_\theta(v)) \geq \tau\Big). \tag{35}$$

*Then,*

$$\pi_\tau(\theta;\phi) \leq \frac{1}{\tau}\,\mathbb{E}_{v\sim p(v)}\big[D_\phi(G_\theta(v))\big] = \frac{1}{\tau}\,\mathcal{L}_{adv}(\theta;\phi). \tag{36}$$

*If, in addition, $p(v)$ is implemented by uniform sampling over discrete view buckets, namely $p(s) = \frac{1}{|\mathcal{S}|}$ and $v \sim p(v \mid s)$, then for every bucket $s \in \mathcal{S}$,*

$$\mathbb{P}_{v\sim p(v|s)}\Big(D_\phi(G_\theta(v)) \geq \tau\Big) \leq \frac{|\mathcal{S}|}{\tau}\, \mathcal{L}_{adv}(\theta; \phi). \tag{37}$$

*Proof.* Eq. (36) follows from Markov's inequality applied to the nonnegative random variable $D_\phi(G_\theta(v))$. For the bucket-wise bound, write $\mathcal{L}_{\text{adv}}(\theta; \phi) = \mathbb{E}_{s\sim p(s)}\mathbb{E}_{v\sim p(v|s)}[D_\phi(G_\theta(v))]$. With $p(s) = \frac{1}{|\mathcal{S}|}$, we have $\mathbb{E}_{v\sim p(v|s)}[D_\phi(G_\theta(v))] \leq |\mathcal{S}|\, \mathcal{L}_{\text{adv}}(\theta; \phi)$ for every $s$, since each term is nonnegative and cannot exceed the sum. Applying Markov's inequality conditionally on $s$ yields Eq. (37). □

**Lemma 7** (Covering Continuous Viewpoints via Bucket Lipschitzness)**.** *Assume the composed function $F_{\theta,\phi}(v) = D_\phi(G_\theta(v))$ is $L_F$-Lipschitz with respect to a viewpoint metric $d(\cdot, \cdot)$:*

$$\big|F_{\theta,\phi}(v_1) - F_{\theta,\phi}(v_2)\big| \leq L_F\, d(v_1, v_2) \qquad \forall v_1, v_2 \in \mathcal{V}. \tag{38}$$

*Suppose $\mathcal{V}$ is partitioned into buckets indexed by $s \in \mathcal{S}$ and each bucket has a representative viewpoint $\bar{v}_s$ such that $d(v, \bar{v}_s) \leq \rho$ for all $v$ in bucket $s$. Then,*

$$\sup_{v\in\mathcal{V}} D_\phi(G_\theta(v)) \leq \max_{s\in\mathcal{S}} D_\phi(G_\theta(\bar{v}_s)) + L_F\, \rho. \tag{39}$$

*Proof.* For any $v \in \mathcal{V}$, let $s$ be its bucket index. By Eq. (38), $D_\phi(G_\theta(v)) \leq D_\phi(G_\theta(\bar{v}_s)) + L_F\, d(v, \bar{v}_s) \leq D_\phi(G_\theta(\bar{v}_s)) + L_F\, \rho$. Taking the supremum over $v$ proves Eq. (39). □

### 3.5.5 Stability and View-Consistent Energy Control

**Theorem 8** (Stability and View-Consistent Fidelity of E-SDS)**.** *Consider E-SDS training with generator objective (Eq. (3))*

$$\mathcal{L}_{NeRF}(\theta; \phi) = \mathcal{L}_{SDS}(\theta) + \lambda_{adv}\, \mathcal{L}_{adv}(\theta; \phi), \tag{40}$$

*and discriminator objective $\mathcal{L}_D(\phi; \theta)$ defined by the margin-based energy loss (Eq. (7), equivalently Eq. (13)), where $D_\phi(\cdot)$ is instantiated as $D_{PAE}(\cdot; \phi)$ (Eq. (9)) with frozen encoder and trainable decoder.*

*Assume: (i) the SDS gradient is bounded as in Lemma 3; (ii) the adversarial gradient is bounded as in Lemma 4; (iii) view-aligned real sampling is used, so $p^\star_{real}(I, v)$ is given by Eq. (10); (iv) $D_\phi(I) \geq 0$ for all $I$; (v) the adversarial subgame admits a local Nash equilibrium as in Lemma 2.*

*Let $(\theta^*, \phi^*)$ be a local equilibrium of the joint training dynamics (alternating updates that minimize $\mathcal{L}_{NeRF}(\theta; \phi)$ in $\theta$ and minimize $\mathcal{L}_D(\phi; \theta)$ in $\phi$). Then:*

1. ***Training Stability.*** *The generator-side gradients remain bounded. For any $\theta \in \Theta$, by the triangle inequality,*

$$\begin{align}
\big\|\nabla_\theta \mathcal{L}_{NeRF}(\theta; \phi)\big\| &\leq \big\|\nabla_\theta \mathcal{L}_{SDS}(\theta)\big\| + \lambda_{adv}\, \big\|\nabla_\theta \mathcal{L}_{adv}(\theta; \phi)\big\| \tag{41} \\
&\leq C_\Theta + \lambda_{adv}\, L_D\, L_G, \tag{42}
\end{align}$$

   *where the last inequality uses Lemmas 3 and 4.*

2. ***View-Consistent Generation in Energy Sense.*** *For any threshold $\tau > 0$, the fraction of viewpoints that yield high-energy (structurally implausible) renderings is controlled by the adversarial objective:*

$$\mathbb{P}_{v\sim p(v)}\Big(D_{\phi^*}(G_{\theta^*}(v)) \geq \tau\Big) \leq \frac{1}{\tau}\, \mathcal{L}_{adv}(\theta^*; \phi^*). \tag{43}$$

   *If $p(v)$ is implemented by uniform sampling over view buckets, then every bucket is also controlled by the same objective via Eq. (37), which prevents degradation on side or back views due to imbalanced viewpoint exposure.*

3. ***Uniform Control over Continuous Viewpoints.*** *If additionally* $F_{\theta^*,\phi^*}(v) = D_{\phi^*}(G_{\theta^*}(v))$ *is Lipschitz and the bucket radius is* $\rho$ *as in Lemma 7, then*

$$\sup_{v \in \mathcal{V}} D_{\phi^*}(G_{\theta^*}(v)) \leq \max_{s \in \mathcal{S}} D_{\phi^*}(G_{\theta^*}(\bar{v}_s)) + L_F\, \rho, \tag{44}$$

*which yields a direct worst-case view-consistency bound once the representative views achieve low energy.*

*In summary, view-aligned sampling (Lemma 1) ensures adversarial supervision is applied over the full viewpoint distribution rather than being dominated by a canonical view, and minimizing* $\mathcal{L}_{adv}$ *enforces that only a small fraction of viewpoints can exhibit high structural energy (Lemma 6), with optional uniform control under a mild Lipschitz condition (Lemma 7). Combined with SDS, the equilibrium preserves diffusion-prior alignment while promoting view-consistent fidelity.*

*Proof.* Let $(\theta^*, \phi^*)$ be a local equilibrium of the joint training dynamics. The three claims follow by direct application of Lemmas 3, 4, 6, and 7.

The view-consistency bound in Eq. (43) follows directly from Lemma 6 with $\phi = \phi^*$ and $\theta = \theta^*$. Bucket-wise control follows from Eq. (37) and the uniform bucket sampling used in Sec. 3.3. Finally, if $F_{\theta^*,\phi^*}$ is Lipschitz on $\mathcal{V}$, Lemma 7 yields Eq. (44). The stability bound in Eq. (42) follows from the triangle inequality together with Lemmas 3 and 4. $\square$

# 4 Experiments

In this section, we evaluate E-SDS on diverse text prompts using quantitative metrics (CLIP, $\text{FID}_{\text{3D}}$, $\text{FID}_{\text{VC}}$, and MEt3R) and qualitative multi-view comparisons (Sec. 4.3), complemented by a human preference study (Sec. 4.5). We additionally evaluate E-SDS on the Single-Object subset of $\text{T}^3$Bench [45] as a standardized text-to-3D benchmark. We further analyze the contribution of PAE and other design choices via ablations (Sec. 4.6), including VAE fine-tuning strategies, energy formulations, viewpoint alignment, and training loss components.

## 4.1 Experimental Details

In this section, we summarize the key experimental setup for evaluating E-SDS. We construct text prompts using object category names from Objaverse [46] and additionally use the 50 prompts from the DreamFusion gallery [1] for standard benchmarking. We use Objaverse only to construct text prompts and do not use any ground-truth 3D geometry, multi-view images, or paired supervision from the dataset. For qualitative evaluation, we sample 50 object categories and use prompt templates such as `'a 3D model of a {object}'` and `'a realistic photo of a {object}'`, where `{object}` is substituted with the category name. For quantitative benchmarking and consistency with prior text-to-3D evaluations, we also adopt the standard set of 50 prompts from the DreamFusion gallery [1]. We additionally evaluate all methods on the Single-Object subset of $\text{T}^3$Bench [45], which contains 100 text prompts. Since our work focuses on single-object text-to-3D generation, we use the Single-Object track and follow the official $\text{T}^3$Bench evaluation protocol. For quantitative evaluation, we render eight views per object from uniformly sampled azimuth angles at a fixed elevation of $30^\circ$, at a resolution of $256 \times 256$. For adversarial energy computation with viewpoint alignment, we use eight uniformly distributed viewpoints, sampled every $45^\circ$ around the object. These eight view buckets are used for adversarial energy computation, while we render eight views for evaluation as described above.

E-SDS is built on the pretrained Latent Diffusion Model (LDM) [15]. We keep the diffusion UNet and the VAE encoder $\text{Enc}(\cdot)$ frozen, and fine-tune only the VAE decoder $\text{Dec}(\cdot)$ to implement the energy critic. The discriminator energy is instantiated as the Perceptual Alignment Energy $D_{\text{PAE}}$ in Eq. (9) and is trained using viewpoint-aligned diffusion reference images (Sec. 3.3). Sensitivity analyses are reported in Sec. 4.7.2 (number of reference images) and 4.6.5 (PAE configuration).

## 4.2 Performance Metrics

We used CLIP score as a text-image alignment metric. To evaluate fidelity without ground-truth 3D assets, we used two complementary FID-style metrics [47] computed on rendered multi-view images. First, $\text{FID}_{\text{3D}}$ follows recent methods [5–7] and computes FID between turntable renderings of generated 3D assets and a large batch of 2D images sampled from the same diffusion prior under the same prompts. Since $\text{FID}_{\text{3D}}$ is fundamentally an image-level statistic, it may fail to penalize geometrically implausible 3D solutions when each view appears individually plausible (*e.g.*, Janus artifacts). Therefore, we introduce $\text{FID}_{\text{VC}}$, which computes viewpoint-conditioned FID by matching each rendered view to a discrete view descriptor and comparing it against diffusion references generated with the same prompt and the matched view descriptor. For fairness, the diffusion references used for $\text{FID}_{\text{3D}}$ and $\text{FID}_{\text{VC}}$ evaluation are generated as a held-out set with disjoint random seeds and are not reused from the diffusion samples used to train the energy critic; all methods share the same held-out reference pool.

To directly evaluate multi-view consistency, we additionally report MEt3R [48], a reference-free metric designed to measure consistency across generated views. MEt3R evaluates cross-view agreement by establishing 3D correspondences between image pairs and comparing their perceptual features in the aligned regions. Lower MEt3R scores indicate stronger multi-view consistency. For each generated 3D object, we compute MEt3R over cyclically adjacent pairs among the eight uniformly sampled evaluation views. Specifically, given the rendered views $\{I_i\}_{i=1}^{8}$ ordered by azimuth, we evaluate the eight pairs $(I_1, I_2), \ldots, (I_7, I_8), (I_8, I_1)$ and average their pairwise MEt3R scores to obtain the object-level consistency score. The final score is averaged over all evaluation prompts, and Table 1 reports the mean and standard deviation over three independent runs.

We further evaluate the generated 3D assets on the Single-Object subset of $\text{T}^3$Bench [45], a standardized benchmark for text-to-3D generation. Following the official evaluation protocol, we report the Quality and Alignment scores, together with their average. Specifically, Quality assesses visual quality and view consistency across multiple rendered views, while Alignment evaluates semantic consistency between the generated 3D content and the input text through multi-view captioning and language-model evaluation.

## 4.3 Comparisons with State-of-the-art Methods

We evaluated our proposed method through quantitative and qualitative comparisons with state-of-the-art SDS-based text-to-3D generation models: DreamFusion [1], ProlificDreamer [5], Consistent3D [4], IT3D [11], JointDreamer [6], and DreamDPO [7]. Following recent works [5, 6], all methods utilized *SD 2.1* [15] for a fair comparison, and we standardized the NeRF backbone to Instant-NGP [49] for all NeRF-based methods. Open-vocabulary text-to-3D generation does not provide paired ground-truth 3D shapes (or reference multi-view renderings) for arbitrary prompts. Therefore, as commonly adopted in prior text-to-3D works [1, 4, 5], we evaluated methods through rendered multi-view images. We measured CLIP score [50] by computing the prompt-image similarity for each rendered view and averaging across views. Following the previous work [5–7], we also used $\text{FID}_{\text{3D}}$, which provides a complementary multi-view fidelity proxy based on turntable renderings and view-agnostic diffusion samples. For $\text{FID}_{\text{VC}}$, we compared rendered views with diffusion reference images sampled from the same frozen diffusion prior conditioned on the matched view descriptor $s(v)$. To ensure fairness, the $\text{FID}_{\text{VC}}$ reference images are generated as an evaluation-only set using disjoint random seeds and are not reused from the diffusion references used to train our energy critic (Sec. 3.3). Note that $\text{FID}_{\text{VC}}$ measures proximity to the prompt- and view-conditioned diffusion prior, serving as a standardized proxy for viewpoint-specific photorealism in open-vocabulary evaluation. Because $\mathrm{FID}_{\mathrm{3D}}$ and $\mathrm{FID}_{\mathrm{VC}}$ are computed with the same frozen diffusion prior for all methods, a lower score indicates a closer match to the diffusion-induced target distribution under the corresponding conditioning, and improvements are not a trivial artifact of changing the reference generator. We additionally report MEt3R [48] to directly evaluate multi-view consistency among the rendered views. For the main quantitative comparison, we conduct three independent runs with different random seeds and report the mean and standard deviation for all metrics. We further evaluate all methods on the 100 prompts from the Single-Object subset of $\mathrm{T}^3$Bench [45], following its official Quality and Alignment evaluation protocol.

**Table 1:** Performance comparisons with text-to-3D methods. $\mathrm{FID}_{\mathrm{VC}}$ is computed against an independently generated view-conditioned diffusion reference set. Results are reported as mean ± standard deviation over three independent runs.

| **Method** | CLIP (↑) | $\mathrm{FID}_{\mathrm{3D}}$ (↓) | $\mathrm{FID}_{\mathrm{VC}}$ (↓) | **MEt3R (↓)** |
| --- | --- | --- | --- | --- |
| DreamFusion [1] | 0.310±0.006 | 118.9±3.2 | 132.5±4.1 | 0.228±0.014 |
| ProlificDreamer [5] | 0.336±0.005 | 107.0±2.7 | 124.7±3.6 | 0.205±0.012 |
| Consistent3D [4] | 0.338±0.004 | 102.8±2.4 | 105.7±3.0 | 0.178±0.010 |
| IT3D [11] | 0.341±0.004 | 99.3±2.1 | 104.6±2.8 | 0.186±0.011 |
| JointDreamer [6] | 0.349±0.003 | 99.2±2.0 | 102.4±2.5 | 0.154±0.009 |
| DreamDPO [7] | 0.350±0.003 | 98.9±1.9 | 101.1±2.4 | 0.166±0.009 |
| **E-SDS (ours)** | **0.362**±0.003 | **95.3**±1.7 | **89.5**±2.0 | **0.132±0.008** |

**Table 2:** Performance comparison on the Single-Object subset of $\mathrm{T}^3$Bench [45].

| **Method** | **Quality (↑)** | **Alignment (↑)** | **Average (↑)** |
| --- | --- | --- | --- |
| DreamFusion [1] | 26.1 | 25.0 | 25.6 |
| ProlificDreamer [5] | 49.8 | 46.9 | 48.4 |
| Consistent3D [4] | 50.7 | 47.6 | 49.2 |
| IT3D [11] | 52.1 | 48.8 | 50.5 |
| JointDreamer [6] | 54.0 | 50.2 | 52.1 |
| DreamDPO [7] | 54.9 | 51.5 | 53.2 |
| **E-SDS (ours)** | **57.2** | **54.1** | **55.7** |

As shown in Table 1, E-SDS achieves the highest CLIP score and the lowest $FID_{3D}$ and $FID_{VC}$, indicating improved semantic alignment and fidelity under the same frozen diffusion prior.

Compared to the strongest baseline (DreamDPO), E-SDS reduces $FID_{VC}$ by 11.6 while reducing $FID_{3D}$ by 3.6, showing consistent improvements under both evaluation metrics. In particular, when directly evaluating multi-view consistency with MEt3R, E-SDS achieves the lowest score of 0.132, reducing the score by 14.3% compared with JointDreamer (0.154), the strongest baseline under this metric. This result demonstrates that our viewpoint-aligned energy guidance substantially improves consistency across rendered viewpoints.

These gains stem from our viewpoint-aligned energy critic. Viewpoint-aligned real sampling provides matched diffusion references for each view bucket, preventing the critic from exploiting viewpoint-marginal shortcuts and supplying informative feedback for non-frontal views. Combined with the multi-scale PAE, which regularizes both pixel space and deep VAE features, E-SDS discourages 3D fields that cannot achieve low energy consistently across viewpoints, leading to more coherent geometry and more realistic multi-view renderings. Since all methods share the same held-out diffusion reference sets for $\mathrm{FID}_{\mathrm{3D}}$ and $\mathrm{FID}_{\mathrm{VC}}$ evaluation, these improvements are not a trivial artifact of changing the reference generator. The results on the Single-Object subset of $T^3$Bench in Table 2 further confirm the effectiveness of E-SDS under a standardized text-to-3D evaluation protocol. E-SDS achieves Quality and Alignment scores of 57.2 and 54.1, respectively, resulting in the highest average score of 55.7 among the evaluated methods. These results suggest that viewpoint-aligned energy guidance provides informative supervision across different viewpoints, while multi-scale PAE introduces perceptual and structural regularization, jointly contributing to improved generation quality and text alignment. Figures 3 and 4 present qualitative comparisons of 3D generation results from multiple viewpoints across different methods. Although all models are guided by the same textual prompts, the visual quality of the resulting 3D shapes varies significantly in terms of realism, geometric fidelity, and prompt adherence. The E-SDS framework consistently produces sharper contours, structurally faithful geometry, and photorealistic textures compared to prior SDS-based approaches. Baseline methods show prompt alignment but typically exhibit structural artifacts, over-smoothing, or unnatural appearances.

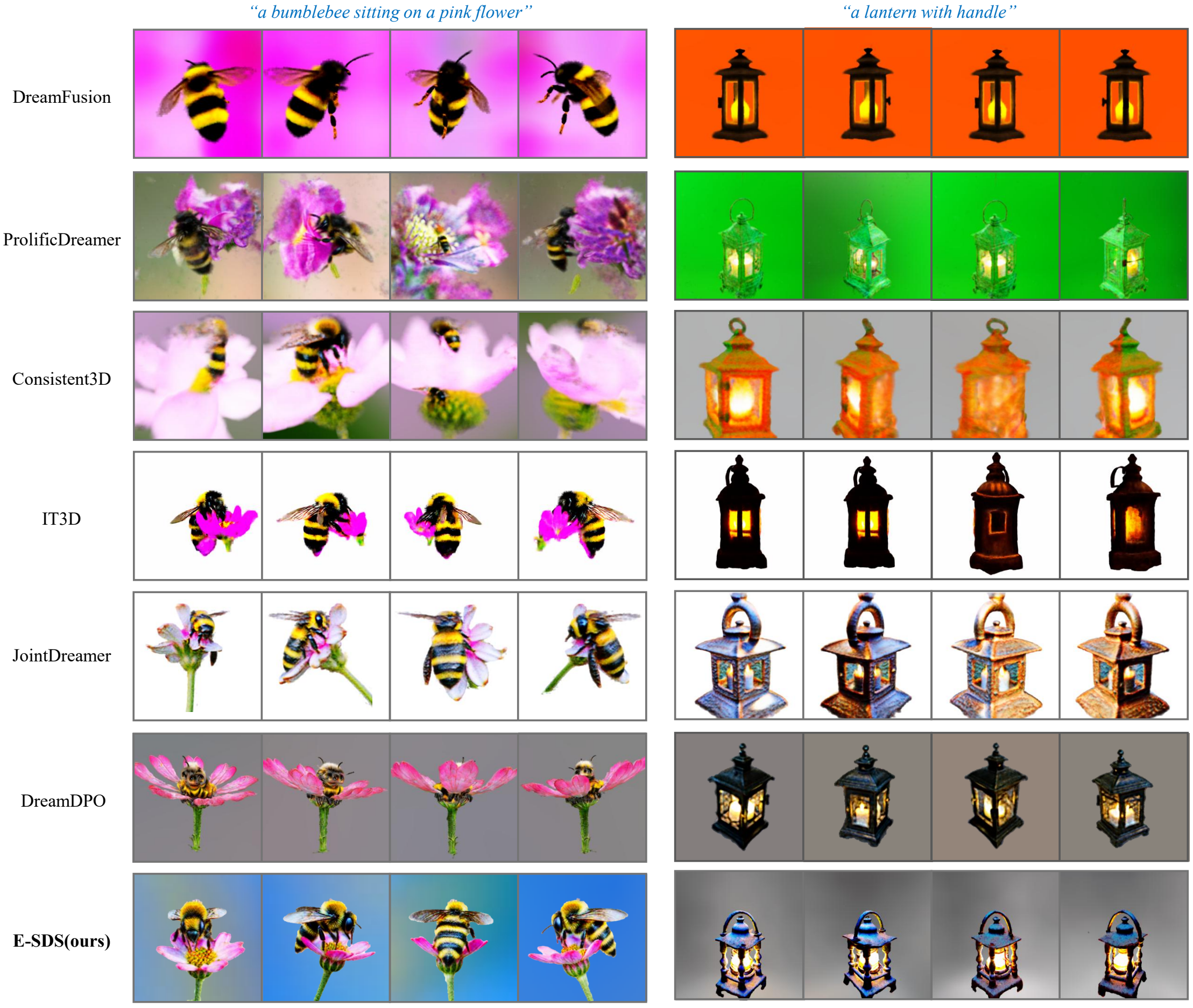

**Figure 3:** Comparisons with text-to-3D methods: DreamFusion, ProlificDreamer, Consistent3D, IT3D, JointDreamer, and DreamDPO. All methods are evaluated with the same diffusion prior (SD 2.1 [15]) and the same NeRF backbone (Instant-NGP [49]) for NeRF-based methods.

Specifically, SDS-based baselines often converge to view-dependent artifacts or over-smoothed geometry because individual views can be optimized without enforcing global 3D consistency. DreamFusion [1] and Consistent3D [4] can exhibit blurred textures or simplified surface structures, while ProlificDreamer [5] improves texture fidelity but may still suffer from residual cross-view misalignment. IT3D [11] introduces adversarial refinement with explicitly synthesized posed views; however, the reference quality and pose coverage can still be constrained by the underlying coarse 3D and view synthesis process, leaving failure cases at hard transition viewpoints. JointDreamer [6] improves multi-view coupling by jointly optimizing multiple views, yet the appearance can remain less photorealistic due to reliance on rendered RGB supervision from a limited camera set. DreamDPO [7] leverages preference-based feedback, but the reward remains view-based and can still be exploited by view-specific texture solutions. In contrast, E-SDS trains a view-aligned energy critic on diffusion-sampled references and minimizes a multi-scale VAE feature energy across viewpoints, yielding both cleaner geometry and more realistic textures (Fig. 3).

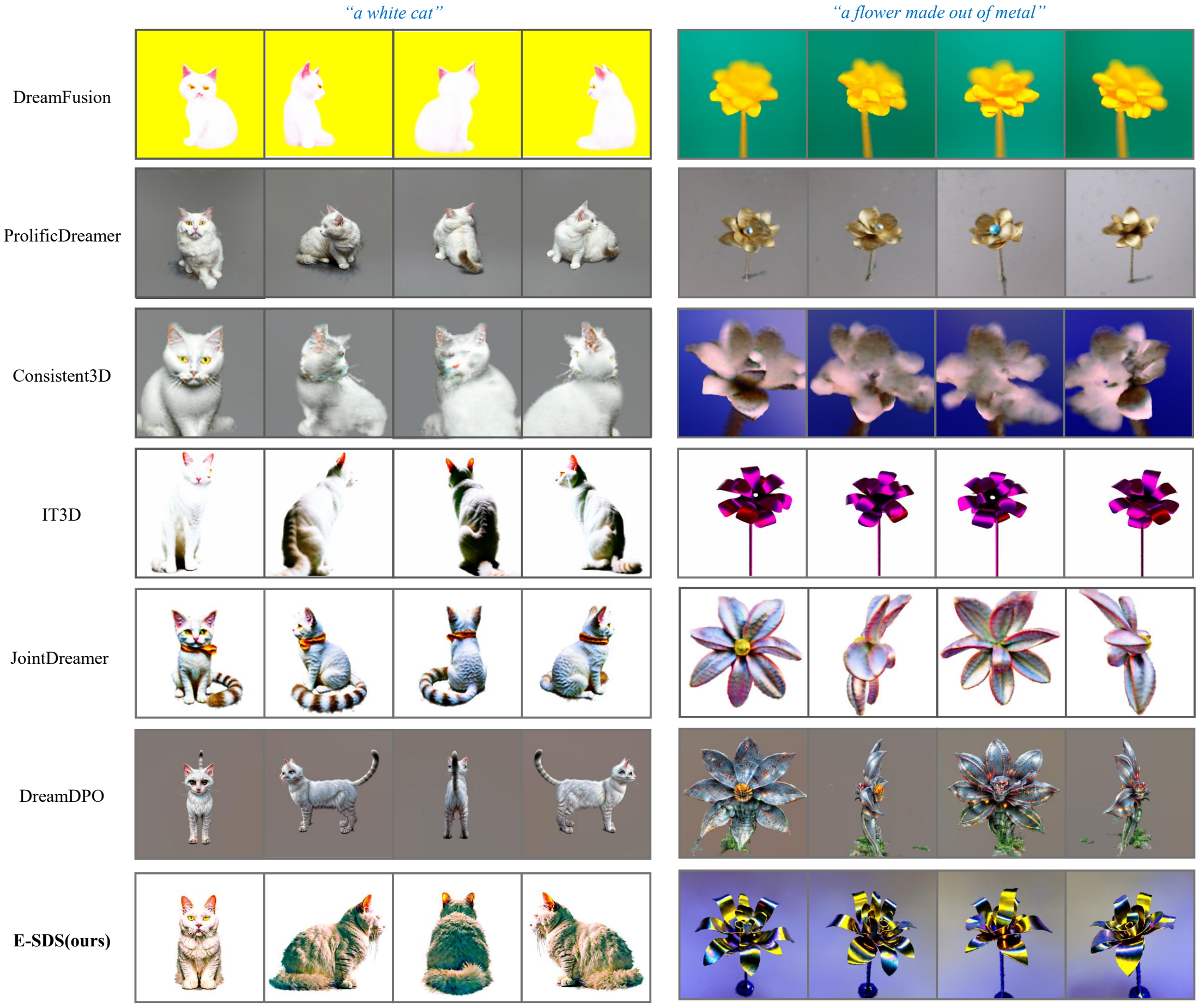

**Figure 4:** Additional comparisons with text-to-3D methods: DreamFusion, ProlificDreamer, Consistent3D, IT3D, JointDreamer, and DreamDPO.

For example, in Fig. 3, E-SDS preserves fine anatomical details for the *bumblebee* and produces clean, well-structured handles for the *lantern* consistently across views. Also, in Fig. 4, our method consistently produces well-defined structures and semantically faithful appearances, even in prompts involving fine-grained or abstract concepts (*e.g.*, *metal*), whereas several baselines exhibit symptoms that suggest insufficient structural modeling or weak semantic grounding.

These observations not only validate the perceptual advantages of E-SDS but also highlight the importance of geometrically aware training signals in bridging the gap between rich 2D diffusion priors and view-consistent 3D generation. Overall, the proposed view-aligned energy critic with PAE reduces over-smoothing and view-dependent artifacts, leading to clearer multi-view renderings and improved quantitative scores.

## 4.4 Qualitative Analysis of E-SDS Results

This section provides a visual assessment of the realism and geometric fidelity of the 3D results generated by the proposed E-SDS framework. To evaluate generalization across prompts, we use a diverse subset of textual queries from the DreamFusion gallery [1]. Figure 5 provides a detailed qualitative evaluation of our method across three key aspects of 3D generation: realism, structural plausibility, and generative diversity.

**(a) Photo-realism and Detail Preservation.** In Fig. 5(a), E-SDS produces visually compelling and richly textured 3D shapes that exhibit high degrees of photorealism. Objects such as “*an opulent couch from the palace of Versailles*” clearly illustrate the model’s ability to capture intricate surface details and complex material properties, attributes that often degrade in SDS-only pipelines due to over-smoothing. The success in these challenging cases can be attributed to our Perceptual Alignment Energy (PAE), which aligns multi-scale features between encoder and decoder representations, thereby preserving fine geometry throughout optimization.

**(b) Structural Consistency.** Figure 5(b) highlights the robustness of our framework in preserving stable and plausible geometry throughout the generation process. For instance, the generated “*steam engine train*” maintains its structural plausibility in all rendered views, including regions that are typically prone to distortion, such as wheels, rails, and undercarriages. Such fidelity arises from the feature-space supervision enforced by our energy-based discriminator, which promotes alignment beyond pixel-level projections. In contrast to conventional SDS approaches that rely solely on gradients from the diffusion model for optimization, E-SDS incorporates feature-aware adversarial feedback, encouraging structurally plausible geometry and maintaining stable shapes over the entire course of optimization.

**(c) Generative Diversity.** In Fig. 5(c), we test the model’s ability to produce diverse yet semantically faithful outputs under the same prompt, such as “*a drawing of cozy cabin in the woods with a chimney and a porch*.” The results show a wide range of stylistic and structural variations, including differences in cabin shape, window placement, and porch design. This demonstrates that E-SDS preserves the inherent stochasticity of diffusion models, enabling diverse generations without collapsing into a single mode. At the same time, our framework constrains these variations within plausible semantic bounds, ensuring faithfulness to the original text description. In general, these visual results substantiate the core contributions of E-SDS. By combining pixel-level fidelity with feature-level structural alignment, our method effectively bridges the gap between flexibility and control in text-to-3D generation. It supports the creation of realistic, coherent, and semantically grounded 3D assets across a wide range of prompts and object categories.

## 4.5 User Study

To further evaluate 3D generation performance, we conducted a user study on the perceptual quality of 3D scenes generated by our method and the state-of-the-art SDS-based text-to-3D approaches evaluated in Sec. 4.3. Our goal was to evaluate how well each method preserves *3D coherence*, *text-prompt faithfulness*, and *overall visual quality* as perceived by human observers.

We selected 40 diverse prompts from the DreamFusion gallery, following the protocol of Consistent3D [4], ensuring a broad range of object categories (*e.g.*, animals, artifacts, toys, vehicles). For each prompt, we generated 3D models using all methods and rendered eight viewpoints per object with uniformly spaced azimuth angles at a fixed elevation of $30^\circ$. A total of 28 participants (14 female, 14 male; aged 20-41, average 28.5) were recruited for the study. All participants had normal or corrected-to-normal vision and no prior exposure to the evaluated methods. To reduce cognitive load, each participant was shown 10 randomly selected prompts (without repetition) from the 40 and, for each prompt, evaluated the 3D results from all methods side-by-side using either image grids or turntable videos. For each prompt, the presentation order of the seven methods was randomized independently, and the method identities were hidden from the participants to avoid ordering and method-specific biases. We additionally report

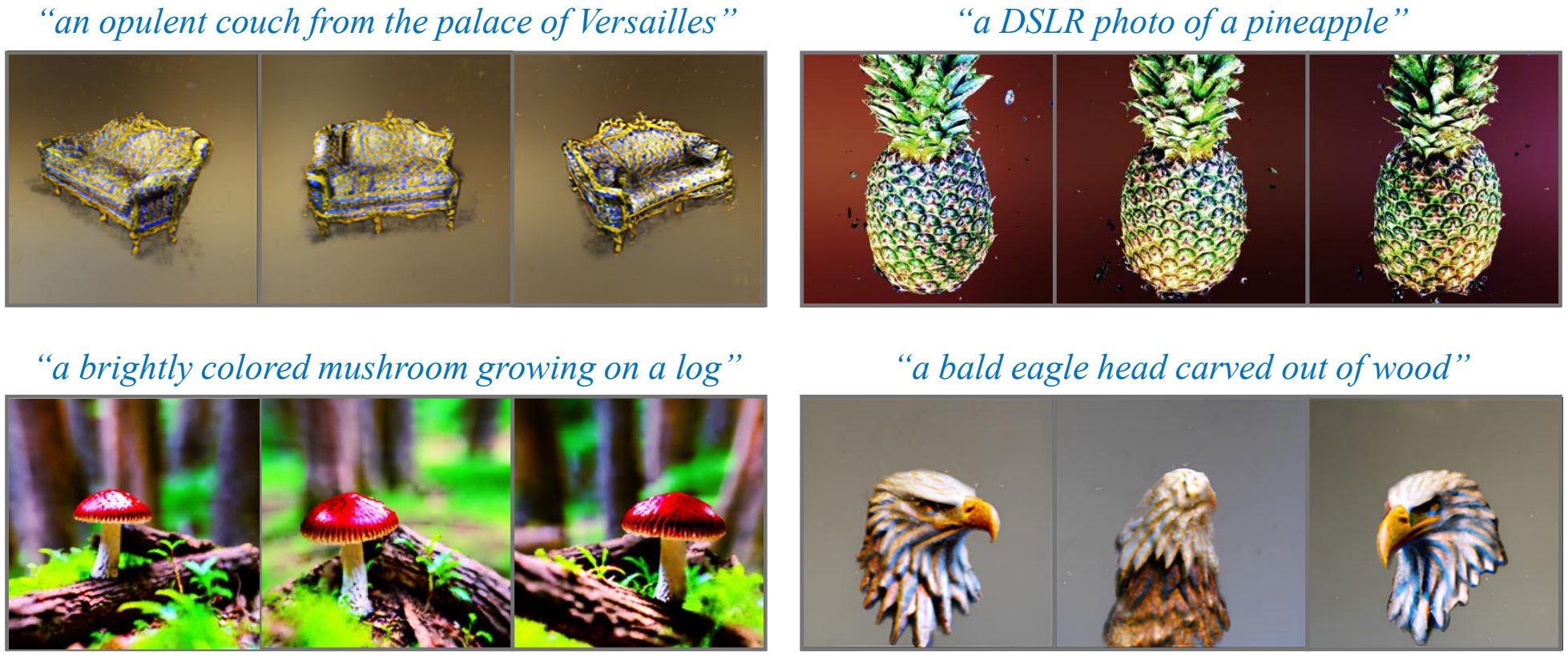

**(a)** Photorealistic 3D textured meshes generated by E-SDS.

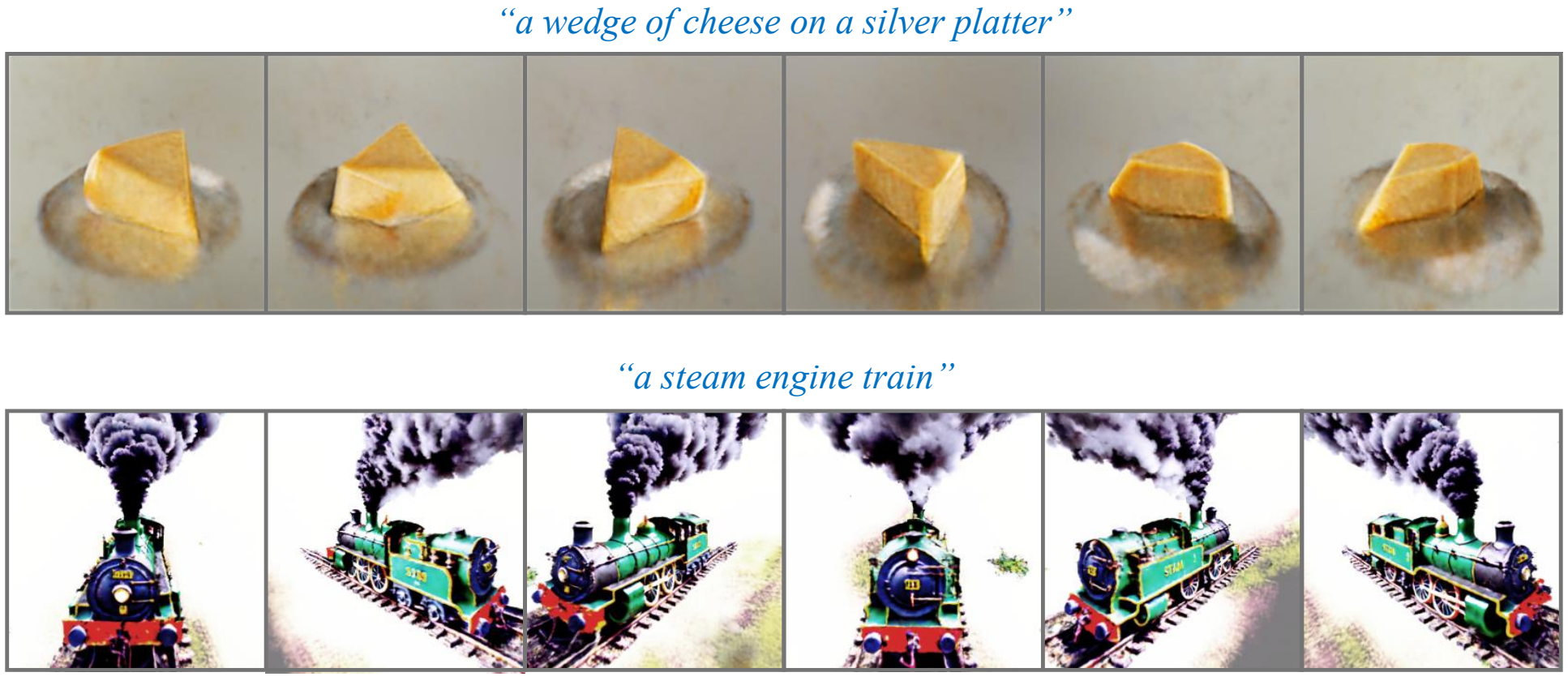

**(b)** Structurally consistent images across different viewpoints generated by E-SDS.

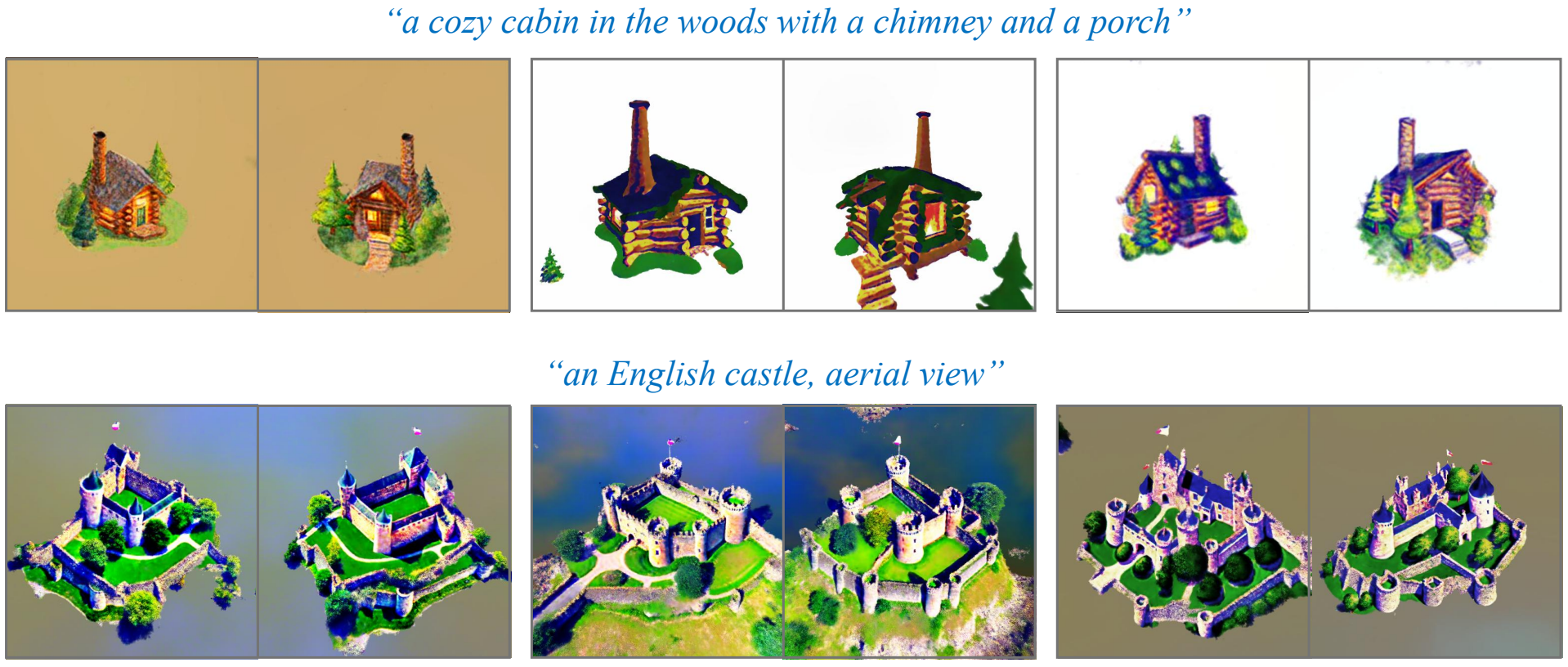

**(c)** Diverse and semantically correct 3D from the same text prompt generated by E-SDS.

**Figure 5:** Qualitative results generated by the proposed E-SDS framework. (a) E-SDS produces high-quality, photo-realistic 3D textured meshes with fine geometric and visual details. (b) The generated renderings are structurally consistent. (c) E-SDS is capable of generating diverse and semantically accurate 3D shapes from the same text prompt, showcasing its generative flexibility.

95% confidence intervals for the first-place preference rates to quantify the uncertainty of the user-study results.

Participants were asked to evaluate each method along the following three perceptual dimensions:

- *3D Coherence*: Are the shapes and geometric structures stable and plausible?

**Table 3:** User preference results (first-place ranking percentage) across three evaluation criteria. Our method outperforms all baselines. Values in brackets indicate 95% confidence intervals.

| **Method** | **3D Coherence (↑)** | **Prompt Faithfulness (↑)** | **Overall Quality (↑)** |
|---|---|---|---|
| DreamFusion [1] | 8.6% [5.9, 12.5] | 7.5% [5.0, 11.2] | 8.9% [6.1, 12.8] |
| ProlificDreamer [5] | 9.6% [6.7, 13.6] | 11.8% [8.5, 16.1] | 11.4% [8.2, 15.7] |
| Consistent3D [4] | 11.4% [8.2, 15.7] | 12.1% [8.8, 16.4] | 12.1% [8.8, 16.4] |
| IT3D [11] | 13.2% [9.7, 17.7] | 13.9% [10.3, 18.4] | 13.6% [10.1, 18.1] |
| JointDreamer [6] | 17.9% [13.9, 22.8] | 16.1% [12.3, 20.9] | 16.8% [12.9, 21.6] |
| DreamDPO [7] | 16.4% [12.5, 21.2] | 17.5% [13.5, 22.4] | 16.8% [12.9, 21.6] |
| **E-SDS (ours)** | **22.9%** [18.4, 28.2] | **21.1%** [16.7, 26.3] | **20.4%** [16.1, 25.5] |

**Table 4:** Unified ablation study of E-SDS. Each variant modifies the indicated components of the full model, while keeping the remaining settings unchanged. Results are reported as mean ± standard deviation over three independent runs with different random seeds.

| **Variant** | **VAE Fine-tuning** | **Energy** | **View Alignment** | **Loss** | | | **CLIP (↑)** | $\text{FID}_{\text{3D}}$ **(↓)** | $\text{FID}_{\text{VC}}$ **(↓)** | **MEt3R (↓)** |
|---|---|---|---|---|---|---|---|---|---|---|
| | | | | **SDS** | **VAE Recon.** | **Adv.** | | | | |
| **Ours** | Decoder | PAE | ✓ | ✓ | ✓ | ✓ | **0.362±0.003** | **95.3±1.7** | **89.5±2.0** | **0.132±0.008** |
| *VAE Fine-tuning* | | | | | | | | | | |
| Full Fine-tuning | Encoder + Decoder | PAE | ✓ | ✓ | ✓ | ✓ | 0.338±0.005 | 110.2±2.7 | 113.8±3.2 | 0.219±0.015 |
| No Fine-tuning | - | PAE | ✓ | ✓ | ✓ | ✓ | 0.314±0.005 | 123.1±3.2 | 127.6±3.8 | 0.216±0.015 |
| *Energy* | | | | | | | | | | |
| Ours − PAE | Decoder | MSE | ✓ | ✓ | ✓ | ✓ | 0.319±0.004 | 128.7±2.8 | 120.1±3.1 | 0.185±0.012 |
| + LPIPS | Decoder | MSE + LPIPS | ✓ | ✓ | ✓ | ✓ | 0.334±0.004 | 112.3±2.5 | 102.9±2.7 | 0.170±0.010 |
| *View-alignment* | | | | | | | | | | |
| Ours − View-alignment | Decoder | PAE | × | ✓ | ✓ | ✓ | 0.330±0.005 | 114.8±3.1 | 130.2±3.8 | 0.256±0.018 |
| *Loss* | | | | | | | | | | |
| Ours − Adv. loss | Decoder | PAE | ✓ | ✓ | ✓ | × | 0.321±0.005 | 117.8±3.0 | 123.6±3.7 | 0.213±0.014 |
| − VAE recon. loss | Decoder | PAE | ✓ | ✓ | × | × | 0.310±0.006 | 118.9±3.2 | 132.5±4.1 | 0.228±0.014 |

- *Prompt Faithfulness*: How well does the generated object reflect the semantics of the input text?
- *Overall Quality*: Which result is the most visually appealing and realistic?

For each prompt and criterion, participants ranked the seven results from best to worst. These rankings were then converted into preference rates, defined as the percentage of times a method was ranked first among the seven. Table 3 presents the results of the user study, showing the percentage of times each method was ranked first across the three evaluation dimensions.

It is shown that E-SDS is the most preferred across all evaluation dimensions. Specifically, users selected our method as the best in over 20% of cases, surpassing the second-best method by margins of +5.0% in 3D coherence, +3.6% in prompt alignment, and +3.6% in overall quality. Although recent baselines narrow the gap on view-agnostic evaluation signals, such as CLIP and $\text{FID}_{\text{3D}}$, the user study indicates that perceptual 3D coherence and geometric stability remain decisive in human preference. This observation is consistent with the improvement in multi-view consistency measured by MEt3R in Table 1. We attribute this perceptual advantage to our explicit modeling of perceptual alignments and structured semantic regularization. While prior methods independently address issues like geometric inconsistency or prompt ambiguity, E-SDS effectively integrates these aspects into a unified optimization framework, yielding results that are both quantitatively superior and perceptually preferred.

## 4.6 Ablation Study

### 4.6.1 Analysis of VAE Fine-Tuning Strategy

To further analyze the design of the VAE-based energy critic, we investigate how different VAE

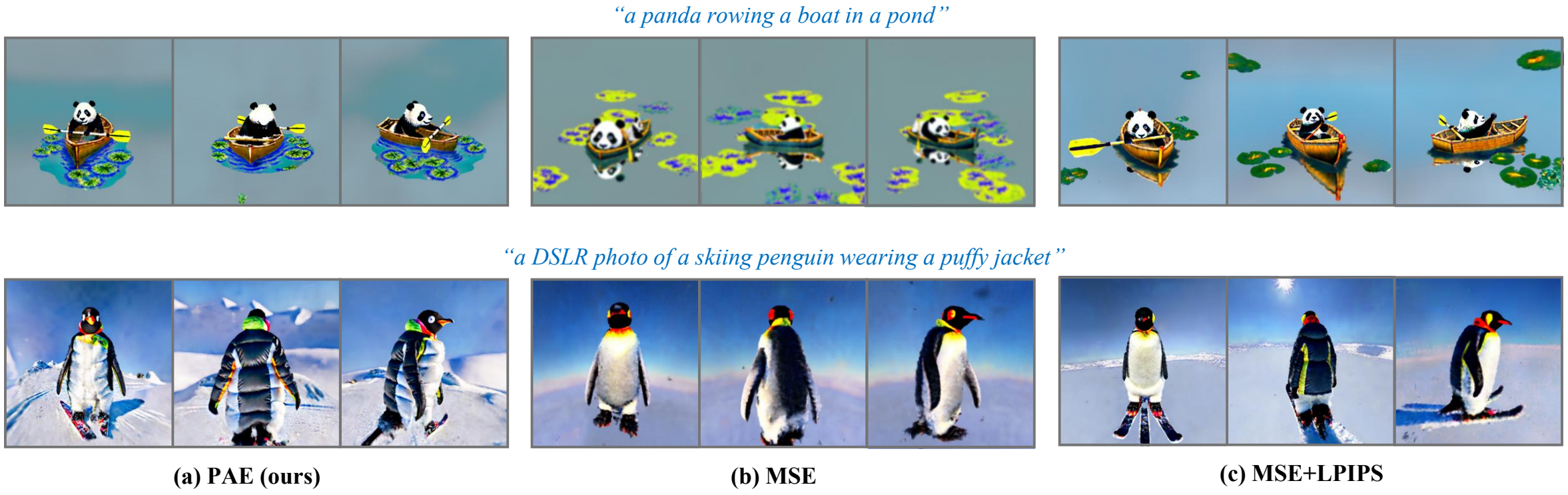

**Figure 6:** Ablation study on Perceptual Alignment Energy (PAE).

fine-tuning strategies affect the final 3D generation performance. We compare three configurations: a fully frozen VAE, our decoder-only fine-tuning strategy, and joint encoder-decoder fine-tuning. All other components, including viewpoint-aligned reference sampling, PAE, and the training loss components, are kept unchanged for a fair comparison.

As shown in Table 4, the fully frozen VAE exhibits degraded performance across all evaluation metrics compared with our decoder-only fine-tuning strategy. Specifically, the fully frozen VAE achieves a CLIP score of 0.314, $\text{FID}_{\text{3D}}$ of 123.1, $\text{FID}_{\text{VC}}$ of 127.6, and MEt3R of 0.216, compared with 0.362, 95.3, 89.5, and 0.132 for our method, respectively. These results suggest that without fine-tuning, the VAE cannot adequately adapt to the target reference distribution, limiting its ability to provide effective guidance. Joint encoder-decoder fine-tuning improves the CLIP and FID metrics compared with the fully frozen setting, but its MEt3R score remains similarly degraded. Specifically, joint fine-tuning achieves a CLIP score of 0.338, $\text{FID}_{\text{3D}}$ of 110.2, $\text{FID}_{\text{VC}}$ of 113.8, and MEt3R of 0.219. This suggests that updating the pretrained encoder may encourage overfitting to individual reference views, potentially altering the pretrained feature representation and weakening multi-view consistency.

In contrast, our decoder-only fine-tuning strategy achieves the best performance across all evaluation metrics. By freezing the encoder while fine-tuning only the decoder, our method preserves the pretrained perceptual representation while allowing the VAE to adapt to the target reference distribution. These results support our design choice of preserving the pretrained encoder representation while adapting the decoder to improve both generation quality and multi-view consistency.

### 4.6.2 Analysis of Perceptual Alignment Energy

We performed an ablation study to evaluate the proposed PAE in Sec. 3.4, assessing the influence of various discriminator energy terms on 3D generation quality and consistency. The first configuration uses only pixel-level reconstruction energy, i.e., $D(I_v) = \|I_v - \hat{I}_v\|^2$ in Eq. (6), serving as a low-level baseline without feature-space alignment. The second variant extended this baseline by adding the LPIPS loss [9], a widely used perceptual similarity measure, to examine whether additional perceptual guidance improves visual fidelity. The final configuration corresponds to our full model, which employed PAE for multi-scale feature alignment within the VAE architecture. For a fair comparison, all models were trained under identical conditions. To quantitatively assess the perceptual quality and semantic alignment of the generated results, we rendered multi-view images from the generated shapes and computed the CLIP score [50], $\text{FID}_{\text{3D}}$ [5], $\text{FID}_{\text{VC}}$, and MEt3R [48].

Quantitative results are summarized in Table 4, which consolidates the energy formulation analysis with the other component-wise ablation studies and additionally reports MEt3R. The choice of perceptual term mainly determines how much additional structure and detail the critic can enforce: pixel MSE provides low-level constraints, LPIPS improves local textures and edges, while PAE yields the strongest multi-scale structural regularization within the diffusion-VAE hierarchy, translating into the best scores on both FID metrics. Overall, the PAE-based model achieves the highest CLIP score and the lowest $\text{FID}_{\text{3D}}$ and $\text{FID}_{\text{VC}}$, demonstrating that our energy formulation improves both semantic alignment and visual realism. Furthermore, PAE achieves the lowest MEt3R score among the compared energy formulations, providing additional evidence that multi-scale perceptual alignment contributes to improved consistency across rendered viewpoints.

In contrast, the MSE-only variant performs poorly, underscoring the limitations of pixel-space supervision in capturing high-level structure. Adding LPIPS results in moderate improvement over the MSE-only variant, suggesting the utility of perceptual cues in preserving texture and edge sharpness. However, it still fails to fully enforce geometric consistency across views and struggles with maintaining coherent global structures, particularly in regions with complex spatial configurations. In contrast, PAE-based model leverages the internal hierarchy of the VAE to align both low- and high-level features, leading to substantial improvements in structural fidelity and multi-view alignment.

Qualitative comparisons in Fig. 6 further validate these findings. The MSE-only model often produces blurry renderings with severe structural inconsistencies. The LPIPS-augmented variant sharpens local features such as edges but still struggles with global coherence. In contrast, the model trained with PAE consistently generates cleaner, more structurally faithful renderings, preserving both low-level detail and geometric stability.

These results confirm that the proposed perceptual alignment energy offers a more structured training signal than traditional pixel-based or perceptual losses. In contrast to LPIPS, which depends on external networks, PAE leverages the pretrained VAE itself, allowing for efficient self-supervised structural regularization. By aligning encoder and decoder features across multiple scales, PAE improves local detail and global shape integrity of generated 3D assets, even with sparse view supervision. Together with viewpoint-aligned real sampling, this design provides a robust mechanism to reduce view-dependent shortcuts, which is reflected by the consistent improvements on $\text{FID}_{\text{VC}}$.

### 4.6.3 Analysis of Viewpoint Alignment

To evaluate the contribution of viewpoint-aligned reference sampling, we compare the full E-SDS model with a variant that removes viewpoint alignment while keeping all other components unchanged, including decoder-only VAE fine-tuning, PAE, and the training loss components. Specifically, the variant without viewpoint alignment generates diffusion reference images conditioned solely on the input text prompt, rather than using the corresponding viewpoint descriptors.

As shown in Table 4, removing viewpoint alignment leads to performance degradation across all evaluation metrics. Specifically, the CLIP score decreases from 0.362 to 0.330, while $\text{FID}_{\text{3D}}$ and $\text{FID}_{\text{VC}}$ increase from 95.3 to 114.8 and from 89.5 to 130.2, respectively. In particular, MEt3R increases substantially from 0.132 to 0.256, indicating reduced perceptual agreement between geometrically corresponding regions across rendered viewpoints.

These results suggest that aligning diffusion reference images with their corresponding rendered viewpoints provides more informative supervision across views. Without viewpoint alignment, the energy critic receives reference images that may not correspond to the rendered viewpoints, potentially introducing mismatched guidance during 3D optimization. In contrast, viewpoint-aligned reference sampling allows adversarial gradients from different viewpoints to be propagated to the same shared 3D representation using their corresponding diffusion references. This encourages the underlying NeRF to produce more coherent and view-consistent renderings rather than favoring only canonical viewpoints.

Overall, these results demonstrate the contribution of viewpoint-aligned reference sampling to improving both generation quality and multi-view consistency.

**Table 5:** Comparison of different feature layer sets $\mathcal{L}$ used in PAE. Results are reported as mean ± standard deviation over three independent runs with different random seeds.

| $\lvert\mathcal{L}\rvert$ | $\mathcal{L}$ | CLIP (↑) | $\text{FID}_{\text{3D}}$ (↓) | $\text{FID}_{\text{VC}}$ (↓) |
| --- | --- | --- | --- | --- |
| 1 | $\{0\}$ | 0.319±0.004 | 128.7±2.8 | 120.1±3.1 |
| 3 | $\{1, 2, 3\}$ | 0.302±0.006 | 143.6±4.1 | 139.7±4.3 |
| 3 | $\{0, 1, 2\}$ | 0.337±0.004 | 109.4±2.5 | 105.3±2.7 |
| 3 | $\{0, 1, 3\}$ | 0.341±0.004 | 105.1±2.3 | 100.4±2.5 |
| 3 | $\{0, 2, 3\}$ | 0.346±0.003 | 102.6±2.1 | 98.7±2.3 |
| 4 | $\{0, 1, 2, 3\}$ | **0.362**±0.003 | **95.3**±1.7 | **89.5**±2.0 |

#### 4.6.4 Analysis of Training Loss Components

To examine the contributions of the training loss components, we conduct an ablation study by progressively removing the adversarial loss and the VAE reconstruction loss from the full E-SDS framework. Specifically, we first remove the adversarial loss while retaining SDS and VAE reconstruction guidance. We then further remove the VAE reconstruction loss, leaving SDS as the remaining training objective.

As shown in Table 4, removing the adversarial loss leads to performance degradation across all evaluation metrics. The CLIP score decreases from 0.362 to 0.321, while $\text{FID}_{\text{3D}}$ and $\text{FID}_{\text{VC}}$ increase from 95.3 to 117.8 and from 89.5 to 123.6, respectively. MEt3R also increases from 0.132 to 0.213, indicating reduced multi-view consistency. These results suggest that reconstruction-based guidance alone is insufficient, as adversarial learning enables the energy critic to distinguish diffusion reference images from generated renderings and guide the generated views toward the reference distribution.

Further removing the VAE reconstruction loss results in an additional performance decline across all evaluation metrics. Specifically, the CLIP score decreases to 0.310, while $\text{FID}_{\text{3D}}$, $\text{FID}_{\text{VC}}$, and MEt3R increase to 118.9, 132.5, and 0.228, respectively. This suggests that reconstruction-based energy provides complementary guidance by penalizing discrepancies between rendered images and their VAE reconstructions, encouraging the generated views to preserve image details and structural plausibility that SDS guidance alone may not sufficiently enforce.

In contrast, the full E-SDS model achieves the best performance across all evaluation metrics. These results support the importance of combining reconstruction-based guidance with adversarial learning to improve both generation quality and multi-view consistency.

#### 4.6.5 PAE Layer and Weight Configuration

**Number of Perceptual Alignment Layers.** We analyzed the effect of selecting different encoder-decoder feature layer pairs $\mathcal{L}$ in the Perceptual Alignment Energy (PAE) term defined in (9). Our framework is built on the pretrained VAE from the Stable Diffusion architecture [15], which includes an encoder with three downsampling stages and a decoder with three corresponding upsampling stages. Each index $l \in \mathcal{L}$ corresponds to a specific resolution level. For each level $l$, we extract the encoder feature map immediately before the $l$-th downsampling operation and the decoder feature map immediately after the corresponding $l$-th upsampling. This design ensures that feature pairs represent aligned spatial resolutions throughout encoding and decoding.

Importantly, $\mathcal{L} = \{0\}$ refers to the pixel-space comparison between the input image $I_v$ and its reconstruction $\hat{I}_v$, corresponding to a pixel-wise MSE loss. Higher indices, such as $l = 1, 2, 3$, refer to deeper feature-space activations in the encoder and decoder, which represent increasingly abstract and structural image properties.

We evaluated the following six configurations:

- $\{0\}$: Only pixel-wise MSE loss (no perceptual features).

- $\{1, 2, 3\}$: Only multi-scale perceptual features (no pixel supervision).
- $\{0, 1, 2\}$, $\{0, 1, 3\}$, $\{0, 2, 3\}$: Hybrid combinations.
- $\{0, 1, 2, 3\}$: Full configuration combining all available layers.

Unlike previous studies that treat pixel-wise MSE and perceptual features as separate objectives, we define a unified energy-based formulation that flexibly incorporates both. Notably, $\mathcal{L} = \{0\}$ corresponds to a pixel-level MSE comparison between $I_v$ and $\hat{I}_v$, which offers strong local supervision and serves as an anchor for early convergence. Meanwhile, higher-level features ($l = 1, 2, 3$) capture more abstract geometric and semantic patterns but lack spatial fidelity. All models were trained using the protocol described in Sec. 4.1, with prompts from Objaverse [46] and the DreamFusion gallery [1]. We used CLIP score and both FIDs (*i.e.*, $\text{FID}_{\text{3D}}$ and $\text{FID}_{\text{VC}}$) to assess semantic alignment and visual realism, respectively.

Table 5 summarizes the results for six layer configurations. The full configuration $\mathcal{L} = \{0, 1, 2, 3\}$ achieves the best performance, while the configuration $\{1, 2, 3\}$ performs the worst. Interestingly, $\{0\}$ alone performs significantly better than $\{1, 2, 3\}$, demonstrating that pixel-level supervision is essential for maintaining geometric structure and training stability. Although deeper perceptual layers offer richer semantic cues, they struggle to guide learning effectively without the spatial grounding provided by pixel-space reconstruction.

The best performance is consistently achieved when all feature levels are combined ($\{0, 1, 2, 3\}$), leveraging both low-level fidelity and high-level structural regularization. Hybrid configurations also outperform single-mode setups, confirming that multi-scale alignment is more effective than relying on a single feature level. Configurations including the deepest layer 3 showed slightly better results, likely due to its ability to encode global structure. We also explored different encoder-decoder feature pairs within the same resolution scale (*e.g.*, using earlier vs. later activations) in preliminary tests. These variations showed negligible differences in performance, suggesting that while the resolution scale is important, the specific feature location within that scale has a limited impact.

These results validate the design of our unified PAE formulation: pixel-wise losses provide critical low-level constraints, while deeper features contribute structural awareness. A complete alignment across both pixel space and latent space is key to achieving high-quality, geometrically faithful 3D generation.

**Feature Layer Weight Configuration.** To balance the contributions of different resolution levels in the perceptual alignment energy defined in Eq. (9), we assign a weight $\lambda_l$ to each layer $l \in \mathcal{L}$. We fix $\lambda_0 = 1.0$ to ensure strong supervision at the pixel level, providing spatial anchoring and facilitating early convergence during training.

For the remaining layers ($\lambda_1$, $\lambda_2$, $\lambda_3$), we performed a grid search to determine an effective weighting scheme that optimizes both semantic alignment and visual fidelity. We selected the following values. $\lambda_0 = 1.0, \lambda_1 = 0.8, \lambda_2 = 0.6$, and $\lambda_3 = 0.4$.

This progressively decreasing weight design reflects the increasing abstraction of higher-level features, allowing low-resolution structural cues to complement the strong spatial supervision from pixel-level alignment. We found this configuration to be effective in enforcing multi-scale consistency without overemphasizing noisy high-level activations.

#### 4.6.6 Comparison with the GAN Baseline

To validate the effectiveness of our energy-based adversarial training, we compared our method with the GAN [22] baseline. In the standard GANs [22] framework, the discriminator is trained to classify inputs as either real or fake using a binary cross-entropy (BCE) loss, while the generator learns to produce samples that can fool the discriminator into making incorrect predictions. Thus, for the standard GAN, the discriminator loss (*i.e.*, $\mathcal{L}_D$ in (7)) and the generator loss (*i.e.*,

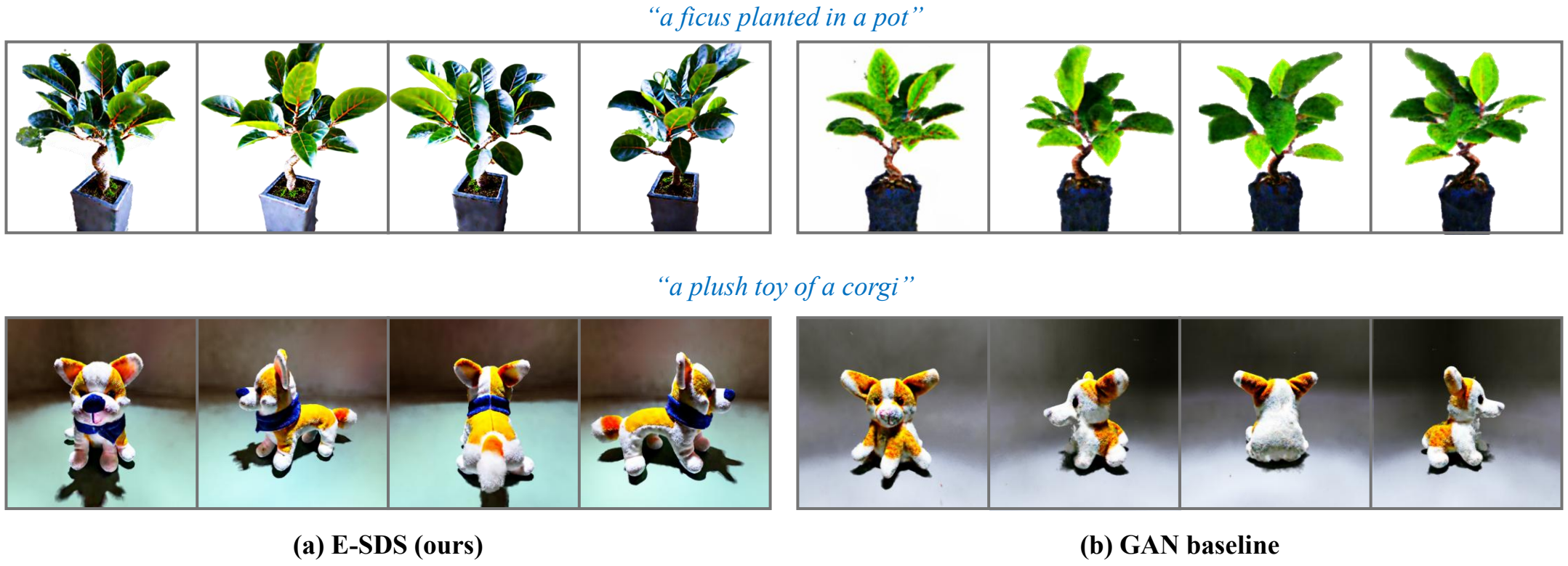

**Figure 7:** Comparisons with (a) the proposed method and (b) the standard GAN.

**Table 6:** Performance Comparison with the standard GAN. Results are reported as mean ± standard deviation over three independent runs with different random seeds.

| **Method** | CLIP (↑) | $\text{FID}_{\text{3D}}$ (↓) | $\text{FID}_{\text{VC}}$ (↓) |
| --- | --- | --- | --- |
| GAN baseline | 0.323±0.005 | 111.6±2.9 | 110.3±3.2 |
| **E-SDS (ours)** | **0.362**±0.003 | **95.3**±1.7 | **89.5**±2.0 |

$\mathcal{L}_{adv}$ in (8)) can be represented in the standard GAN as follows:

$$\mathcal{L}_{adv}^{\text{GAN}} = \mathbb{E}_{I_v^{\text{gen}}} \left[ -\log C(I_v^{\text{gen}}) \right], \tag{45}$$

$$\mathcal{L}_{D}^{\text{GAN}} = \mathbb{E}_{I_v^{\text{real}}} \left[ -\log C(I_v^{\text{real}}) \right] + \mathbb{E}_{I_v^{\text{gen}}} \left[ -\log \left( 1 - C(I_v^{\text{gen}}) \right) \right]. \tag{46}$$

Here, $C(\cdot)$ denotes the binary discriminator output in the GAN baseline. In contrast, our method adopts an energy-based adversarial learning strategy inspired by EBGAN [12], where the discriminator is implemented as an autoencoder that assigns a continuous energy score to each sample based on its reconstruction error. This formulation offers more structured and informative feedback, guiding the generator beyond realism toward improved geometric fidelity.

Unlike standard GANs that require training a separate discriminator network, our approach leverages the pretrained VAE from the latent diffusion model to serve as the energy-based discriminator, eliminating the need for additional components. The encoder $\text{Enc}(\cdot)$, pretrained on large-scale image datasets, remains fixed to preserve the learned VAE prior, while only the decoder $\text{Dec}(\cdot)$ is fine-tuned during adversarial training to adapt to the distribution of generated views. Moreover, by enforcing feature-level consistency between encoder and decoder at multiple scales, our method provides additional structural regularization. This leads to improved geometric fidelity and better visual quality in the final 3D outputs, addressing a key limitation in prior SDS-based approaches.

For both methods, we optimize the same overall NeRF objective in Eq. (3) with an identical SDS term and the same balancing weight $\lambda_{\text{adv}}$. The difference lies in the adversarial component: the GAN baseline uses the BCE-based objectives in Eq. (46), whereas E-SDS uses the energy-based objectives in Eqs. (7) and (8). For a fair comparison, we adopt the same architecture as the encoder from the pretrained VAE in Stable Diffusion for the GAN discriminator. To enable binary classification, we add a fully connected layer followed by a sigmoid activation to the final feature layer, producing a scalar value between 0 and 1. For evaluation, we follow the same protocol as in Sec. 4.3 and report CLIP score [50] to measure prompt-image alignment. We also report $\text{FID}_{\text{3D}}$ [5] and $\text{FID}_{\text{VC}}$ to measure fidelity to the diffusion-sampled reference distributions used for evaluation (view-agnostic and view-conditioned, respectively).

Table 6 compares the performance of our method with a standard GAN-based baseline using a binary classification discriminator. Our approach consistently outperforms the GAN baseline, achieving higher CLIP scores, and lower $\text{FID}_{\text{3D}}$ and $\text{FID}_{\text{VC}}$ scores. These metrics demonstrate that our energy-based framework improves semantic alignment with the input text and visual realism of generated samples. In particular, the reduced $\text{FID}_{\text{3D}}$ and $\text{FID}_{\text{VC}}$ indicate that our method produces renderings that are closer to the diffusion-sampled reference distributions used for evaluation. Meanwhile, the improved CLIP score demonstrates enhanced semantic consistency between the generated 3D renderings and guiding text prompts.

Figure 7 presents qualitative comparisons between our method and the GAN baseline. Our approach generated 3D outputs with sharper geometry, more stable overall structure, and stronger alignment with the input prompt. In contrast, the GAN model generates blurry shapes and unnatural artifacts, indicating weaker structural supervision. This suggests that our VAE-based discriminator effectively provides more detailed and richer training signals than the binary feedback used in traditional GANs.

For a fair comparison, both the GAN baseline and E-SDS optimize the NeRF using the same objective template in (3) with the same $\lambda_{\text{adv}}$. The key difference lies in the discriminator design and the corresponding adversarial losses: the GAN baseline uses the classifier-based losses in Eq. (46), whereas E-SDS uses the energy-based losses in Eqs. (7) and (8) with a VAE-based energy critic. Unlike the GAN baseline that relies on a separate binary classifier, our framework operates within the latent diffusion architecture, preserving VAE priors and enabling better generalization from limited multi-view data. In NeRF-based generation, the limited number of synthesized multi-view images makes conventional discriminators susceptible to overfitting. By constraining learning to the decoder and freezing the encoder, which encodes stable priors from large-scale pretraining, our method mitigates this risk and ensures robust discriminator performance. This setup promotes structural regularization, enhancing geometric integrity and overall shape fidelity. These findings confirm that our approach enhances perceptual quality and geometric consistency in NeRF-based text-to-3D synthesis under comparable training settings.

## 4.7 Adversarial Training Sensitivity

### 4.7.1 Adversarial Balancing Parameter $\lambda_{\text{adv}}$

In this section, we analyzed the effect of the adversarial balancing parameter $\lambda_{\text{adv}}$ in our final objective function defined in (3). This parameter controls the influence of the energy-based adversarial loss relative to the standard SDS loss, and thus plays a key role in determining the photorealism and text-image alignment of the generated results. Following the setup described in Sec. 4.1, we conducted experiments using text prompts from Objaverse [46] and the DreamFusion gallery [1]. We evaluated the performance using CLIP score for semantic alignment and two FID-style metrics, $\text{FID}_{\text{3D}}$ and $\text{FID}_{\text{VC}}$ (Sec. 4.2), for visual fidelity. To determine the optimal value of $\lambda_{\text{adv}}$, we tested values of 0.05, 0.1, 0.2, and 0.4. Table 7 summarizes the results under these settings.

Overall, we observed a non-linear relationship between $\lambda_{\text{adv}}$ and performance: both overly small and overly large values degraded results, while moderate values yielded the best trade-off. When $\lambda_{\text{adv}} = 0.05$, the adversarial signal is too weak, resulting in under-regularized outputs with higher FIDs (*i.e.*, lower photorealism) and reduced CLIP scores. Conversely, setting $\lambda_{\text{adv}} \geq 0.2$ excessively amplifies the adversarial gradient, which can lead to suboptimal convergence and visual artifacts. In particular, CLIP scores improve steadily from 0.330 at $\lambda_{\text{adv}} = 0.05$ to a peak of 0.362 at 0.1, then drop again for larger values, reflecting that excessive adversarial signals may harm semantic alignment. We found that $\lambda_{\text{adv}} = 0.1$ provides the best balance between guidance and stability, achieving the highest CLIP score and lowest FIDs. Therefore, we adopt this value as the default setting for the remaining experiments unless otherwise specified.

**Table 7:** Sensitivity analysis of the adversarial balancing parameter $\lambda_{\text{adv}}$. Results are reported as mean ± standard deviation over three independent runs with different random seeds.

| **Method** | CLIP (↑) | $\text{FID}_{\text{3D}}$ (↓) | $\text{FID}_{\text{VC}}$ (↓) |
| --- | --- | --- | --- |
| 0.05 | 0.330±0.005 | 119.8±3.0 | 114.3±3.3 |
| 0.10 | **0.362**±0.003 | **95.3**±1.7 | **89.5**±2.0 |
| 0.20 | 0.345±0.003 | 98.6±2.0 | 96.2±2.2 |
| 0.40 | 0.331±0.005 | 106.2±2.7 | 103.6±3.0 |

### 4.7.2 Number of Real Samples

This section investigates how the number of real image samples used in the energy-based adversarial training described in Sec. 3.3 influences the final quality and text-image alignment of generated 3D content. In adversarial training guided by a text-to-image diffusion model, maintaining a stable and distinguishable energy gap between real and generated images is crucial for effective learning. Since the energy-based discriminator learns to differentiate between these two distributions based on reconstruction error, the diversity and quality of real samples play an important role in shaping the generator's learning signal. To analyze the impact of the real sample quantity, we conducted experiments using different numbers of real images per viewpoint: 100, 500, 1000, 1500, and 2000. All real samples were pre-generated using the same pretrained text-to-image diffusion model [15] and identical prompts used in SDS optimization. For each prompt, real images were synthesized once and consistently reused during training to approximate the true data distribution. This strategy avoids run-time overhead and ensures stable, comparable reference signals across training epochs. The experiment was conducted using the same text prompts as those in the main experiments (see Sec. 4.1), which were sourced from Objaverse [46] and the DreamFusion gallery [1].

Quantitative results, reported in Table 8, show how CLIP score and both FIDs vary according to the number of real samples. The results reveal that when the number of real samples is too small (*e.g.*, 100 or 500), performance significantly degrades due to insufficient data diversity, leading to poor generalization. In particular, we observed lower CLIP scores, and higher $\text{FID}_{\text{3D}}$ and $\text{FID}_{\text{VC}}$ in these cases, indicating blurry outputs and reduced semantic alignment with input text.

Performance improves considerably when increasing the number to 1000, yielding the best CLIP scores and both FIDs. Interestingly, increasing the number further to 1500 or 2000 provides marginal or even diminishing returns. This may be attributed to over-smoothing of the energy distribution, which can weaken the contrastive signal between real and fake samples. Additionally, larger real sample pools can reduce the likelihood that each sample participates in training frequently, especially under fixed batch size and training steps, making the discriminator less responsive to generated outputs. Therefore, we select 1,000 real samples per viewpoint bucket (8,000 per prompt with 8 buckets) as the optimal configuration, balancing diversity, efficiency, and performance. This setting ensures stable adversarial training without introducing unnecessary computational or data overhead while still enabling robust structural supervision for SDS optimization.

**Table 8:** Performance comparisons on the number of real samples per view bucket used in energy-based adversarial training. Results are reported as mean ± standard deviation over three independent runs with different random seeds.

| **Number of Real Samples** | CLIP **(**↑**)** | $FID_{3D}$ **(**↓**)** | $FID_{VC}$ **(**↓**)** |
| --- | --- | --- | --- |
| 100 | 0.324±0.005 | 117.8±3.2 | 101.3±3.0 |
| 500 | 0.337±0.004 | 105.1±2.5 | 99.8±2.6 |
| 1000 | **0.362**±0.003 | **95.3**±1.7 | **89.5**±2.0 |
| 1500 | 0.347±0.003 | 98.6±2.0 | 94.1±2.2 |
| 2000 | 0.341±0.004 | 101.2±2.3 | 97.5±2.5 |

# 5 Conclusion

We introduced Energy-Guided Score Distillation Sampling (E-SDS), which augments SDS with a parameter-efficient VAE-based energy critic trained on viewpoint-aligned diffusion samples and a multi-scale Perceptual Alignment Energy (PAE). Because E-SDS only adds an energy term defined on clean renderings and does not alter the diffusion denoiser, it can be integrated into existing latent-SDS pipelines as a drop-in structural regularizer. By reusing the diffusion VAE feature hierarchy (freezing the encoder and fine-tuning only the decoder), E-SDS provides continuous, view-aligned structural feedback without external supervision and without introducing a separate discriminator architecture. Extensive experiments demonstrate consistent gains in photorealism and multi-view coherence over recent SDS-based baselines. A limitation is that the energy critic can be sensitive to early-stage NeRF renderings and requires diffusion-sampled reference images for stable adversarial training.

Our theoretical analysis is also subject to certain assumptions. Theorem 8 establishes bounds on the proportion of high-energy viewpoints under the stated assumptions, rather than directly guaranteeing geometric consistency. Specifically, the detectability assumption requires that geometric inconsistencies in the underlying 3D representation be observable from a non-negligible set of viewpoints and reflected in the corresponding view-wise energy measurements. The Lipschitz continuity assumption further requires that these energy measurements vary smoothly with a bounded rate of change, allowing energy control to extend across nearby viewpoints. Although these assumptions may not hold in all cases, our theoretical results should be interpreted as conditional bounds on high-energy viewpoints rather than as a general guarantee of geometric consistency. Nevertheless, our experimental results support the practical effectiveness of the proposed energy-based regularization.

Future work may investigate adaptive training schedules and more efficient reference sampling strategies, while further exploring the relationship between view-wise energy control and geometric consistency under less restrictive assumptions.

# A More Comparisons with the State-of-the-art Methods

This experiment provides additional qualitative comparisons, analysis, and discussion to complement the results presented in Sec. 4.3. The same experimental settings were used, and our proposed method was compared against several recent SDS-based text-to-3D generation models, including DreamFusion [1], ProlificDreamer [5], Consistent3D [4], IT3D [11], JointDreamer [6], and DreamDPO [7]. As in the main experiments (see Sec. 4.1), we used text prompts from Objaverse [46] and the DreamFusion gallery [1] to ensure consistency in evaluation.

The qualitative results are presented in Fig. 4, illustrating the visual differences across methods under identical text conditions. Although all models are guided by the same textual prompts, the visual quality of the resulting 3D shapes varies significantly in terms of realism, geometric fidelity, and prompt adherence.

In particular, results from previous SDS-based methods often show soft or melted geometry boundaries, excessive texture blur, or implausible silhouettes. This is particularly evident in DreamFusion and Consistent3D, structural instability becomes more pronounced at oblique viewpoints or under thin and articulated forms. Although ProlificDreamer, JointDreamer, and DreamDPO offer notable improvements in texture fidelity and general consistency, they still struggle with complex spatial arrangements, often collapsing fine details or structurally implausible parts.

These artifacts are symptomatic of their core limitations: insufficient multi-scale supervision and limited structural plausibility. In contrast, our method introduces structured regularization through feature-aligned energy, which helps enforce both pixel-level faithfulness and global geometric fidelity. This is particularly effective in preserving delicate contours (*e.g.*, the wings of a butterfly or the curvature of a vase), resulting in more coherent and photorealistic renderings.

These observations not only validate the perceptual advantages of E-SDS but also highlight the importance of geometrically aware training signals in bridging the gap between rich 2D diffusion priors and view-consistent 3D generation.

# B Additional Experimental Details

This appendix complements Sec. 4.1 by providing additional implementation details, including optimization settings, viewpoint-aligned diffusion reference generation, the adaptive margin update strategy for $m$, evaluation reference construction, and the PAE configuration. All experiments are conducted on a single NVIDIA RTX PRO 6000 Blackwell Max-Q GPU (96GB).

## B.1 Optimization Configuration

We optimize each 3D representation for 10,000 iterations using Adam. The Instant-NGP representation is optimized with a learning rate of $1 \times 10^{-2}$, while the VAE decoder used as the energy critic is fine-tuned with a learning rate of $1 \times 10^{-5}$. We use an Instant-NGP hash-grid encoding with 16 resolution levels and two features per level. At each optimization iteration, one camera viewpoint is sampled and one rendered view is used for SDS and energy-based guidance, corresponding to a batch size of 1. Under this configuration, optimizing a single 3D asset takes approximately 1.4 hours and requires approximately 22 GB of peak GPU memory.

For SDS, the diffusion timestep is uniformly sampled as $t/T \sim \mathcal{U}(0.02, 0.98)$, and we use the weighting $w(t) = 1 - \bar{\alpha}_t$. The adversarial balancing weight is fixed to $\lambda_{\text{adv}} = 0.1$ throughout the experiments.

## B.2 Viewpoint-Aligned Diffusion References for Adversarial Training

We generate viewpoint-aligned reference images using SD 2.1 with a DDIM sampler of 50 denoising steps and a classifier-free guidance scale of 7.5. We use eight uniformly distributed viewpoint buckets at $45^\circ$ intervals. For each prompt and viewpoint bucket, 1,000 reference images are pre-generated, resulting in 8,000 reference images per prompt. The reference images are generated once and reused throughout the optimization.

All reference images are generated at a resolution of $256 \times 256$ with a batch size of 16. Generating the complete reference set of 8,000 images for one prompt takes approximately 40 minutes and requires approximately 1.5 GB of storage on our hardware. Since the reference images are generated only once and reused throughout optimization, no additional diffusion sampling is required during 3D optimization.

### B.3 Adaptive Margin Update

We update the adaptive margin once after each critic-training epoch. Specifically, let $\{I_i^{\text{gen}}\}_{i=1}^{N_e}$ denote the generated samples observed during epoch $e$. The margin for the subsequent epoch is computed as

$$m^{(e+1)} = \frac{1}{N_e} \sum_{i=1}^{N_e} D_{\text{PAE}}(I_i^{\text{gen}}). \tag{47}$$

The updated margin is kept fixed throughout the next epoch and is recomputed after each epoch. This allows the margin to follow the evolving energy distribution of the generated samples during adversarial optimization.

### B.4 Diffusion References for FID Evaluations

To ensure a fair evaluation, we generate a dedicated diffusion reference set for $\text{FID}_{\text{VC}}$ and $\text{FID}_{\text{3D}}$ using disjoint random seeds, and we do not reuse any diffusion samples that were pre-generated for training the energy critic (Sec. B.2).

For $\text{FID}_{\text{VC}}$, diffusion reference images are sampled conditioned on the same prompt and view descriptor $s(v)$ used for evaluation.

For $\text{FID}_{\text{3D}}$, we follow the previous works [5–7] and sample a large batch of view-agnostic diffusion images per prompt to form the reference set.

### B.5 PAE Configuration

PAE in Eq. (9) enforces multi-scale alignment between encoder and decoder features. In all experiments, we use $|\mathcal{L}| = 4$ layers covering every resolution level of both the VAE encoder and decoder. Each feature layer is weighted by $\lambda_l$ to balance local detail and global structural alignment. We select the weights by grid search and use a progressively decreasing configuration: $\lambda_0 = 1.0$, $\lambda_1 = 0.8$, $\lambda_2 = 0.6$, and $\lambda_3 = 0.4$.

## CRediT Author Contribution Statement

**Jaeeun Ko.** Methodology, Software, Validation, Writing - original draft. **Uchae Jun.** Methodology, Investigation. **Jiwoo Kang.** Conceptualization, Supervision, Writing - review and editing.

## References

[1] Ben Poole, Ajay Jain, Jonathan T. Barron, and Ben Mildenhall. DreamFusion: Text-to-3D using 2D diffusion. In *Proceedings of the International Conference on Learning Representations*, 2023.

[2] Chen-Hsuan Lin, Jun Gao, Luming Tang, Towaki Takikawa, Xiaohui Zeng, Xun Huang, Karsten Kreis, Sanja Fidler, Ming-Yu Liu, and Tsung-Yi Lin. Magic3D: High-resolution text-to-3D content creation. In *Proceedings of the IEEE/CVF Conference on Computer Vision and Pattern Recognition*, pages 300-309. IEEE, 2023.

[3] Rui Chen, Yongwei Chen, Ningxin Jiao, and Kui Jia. Fantasia3D: Disentangling geometry and appearance for high-quality text-to-3D content creation. In *Proceedings of the IEEE/CVF International Conference on Computer Vision*, pages 22246-22256. IEEE, 2023.

[4] Zike Wu, Pan Zhou, Xuanyu Yi, Xiaoding Yuan, and Hanwang Zhang. Consistent3D: Towards consistent high-fidelity text-to-3D generation with deterministic sampling prior. In *Proceedings of the IEEE/CVF Conference on Computer Vision and Pattern Recognition*, pages 9892-9902. IEEE, 2024.

[5] Zhengyi Wang, Cheng Lu, Yikai Wang, Fan Bao, Chongxuan Li, Hang Su, and Jun Zhu. ProlificDreamer: High-fidelity and diverse text-to-3D generation with variational score distillation. In *Proceedings of the Advances in Neural Information Processing Systems*, pages 8406-8441. NeurIPS Foundation, 2023.

[6] Chenhan Jiang, Yihan Zeng, Tianyang Hu, Songcun Xu, Wei Zhang, Hang Xu, and Dit-Yan Yeung. JointDreamer: Ensuring geometry consistency and text congruence in text-to-3D generation via joint score distillation. In *Proceedings of the European Conference on Computer Vision*, pages 439-456. Springer, 2024.

[7] Zhenglin Zhou, Xiaobo Xia, Fan Ma, Hehe Fan, Yi Yang, and Tat-Seng Chua. DreamDPO: Aligning text-to-3D generation with human preferences via direct preference optimization. *arXiv preprint arXiv:2502.04370*, 2025.

[8] Justin Johnson, Alexandre Alahi, and Li Fei-Fei. Perceptual losses for real-time style transfer and super-resolution. In *Proceedings of the European Conference on Computer Vision*, pages 694-711. Springer, 2016.

[9] Richard Zhang, Phillip Isola, Alexei A. Efros, Eli Shechtman, and Oliver Wang. The unreasonable effectiveness of deep features as a perceptual metric. In *Proceedings of the IEEE/CVF Conference on Computer Vision and Pattern Recognition*, pages 586-595. IEEE, 2018.

[10] Anders Boesen Lindbo Larsen, Søren Kaae Sønderby, Hugo Larochelle, and Ole Winther. Autoencoding beyond pixels using a learned similarity metric. In *Proceedings of the International Conference on Machine Learning*, volume 48, pages 1558-1566. PMLR, 2016.

[11] Yiwen Chen, Chi Zhang, Xiaofeng Yang, Zhongang Cai, Gang Yu, Lei Yang, and Guosheng Lin. IT3D: Improved text-to-3D generation with explicit view synthesis. In *Proceedings of the AAAI Conference on Artificial Intelligence*, pages 1237-1244. AAAI Press, mar 2024.

[12] Junbo Zhao, Michael Mathieu, and Yann LeCun. Energy-based generative adversarial network. In *Proceedings of the International Conference on Learning Representations*, 2017.

[13] David Berthelot, Tom Schumm, and Luke Metz. BEGAN: Boundary equilibrium generative adversarial networks. arXiv preprint arXiv:1703.10717, 2017.

[14] Will Grathwohl, Kevin Wang, Joern-Henrik Jacobsen, David Duvenaud, Mohammad Norouzi, and Kevin Swersky. Your classifier is secretly an energy based model and you should treat it like one. In *Proceedings of the International Conference on Learning Representations*. ICLR, 2020.

[15] Robin Rombach, Andreas Blattmann, Dominik Lorenz, Patrick Esser, and Björn Ommer. High-resolution image synthesis with latent diffusion models. In *Proceedings of the IEEE/CVF Conference on Computer Vision and Pattern Recognition*, pages 10684-10695. IEEE, 2022.

[16] Junyoung Seo, Wooseok Jang, Min-Seop Kwak, Hyeonsu Kim, Jaehoon Ko, Junho Kim, Jin-Hwa Kim, Jiyoung Lee, and Seungryong Kim. Let 2D diffusion model know 3d-consistency for robust text-to-3D generation. In *Proceedings of the International Conference on Learning Representations*, 2024.

[17] Christopher B. Choy, Danfei Xu, JunYoung Gwak, Kevin Chen, and Silvio Savarese. 3D-R2N2: A unified approach for single and multi-view 3D object reconstruction. In *Proceedings of the European Conference on Computer Vision*, pages 628-644. Springer, 2016.

[18] Panos Achlioptas, Olga Diamanti, Ioannis Mitliagkas, and Leonidas Guibas. Learning representations and generative models for 3D point clouds. In *Proceedings of the International Conference on Machine Learning*, volume 80, pages 40-49. PMLR, 2018.

[19] Ben Mildenhall, Pratul P Srinivasan, Matthew Tancik, Jonathan T Barron, Ravi Ramamoorthi, and Ren Ng. NeRF: Representing scenes as neural radiance fields for view synthesis. *Communications of the ACM*, 65(1):99-106, 2022.

[20] Alex Yu, Vickie Ye, Matthew Tancik, and Angjoo Kanazawa. PixelNeRF: Neural radiance fields from one or few images. In *Proceedings of the IEEE/CVF Conference on Computer Vision and Pattern Recognition*, pages 4578-4587. IEEE, 2021.

[21] Anpei Chen, Zexiang Xu, Fuqiang Zhao, Xiaoshuai Zhang, Fanbo Xiang, Jingyi Yu, and Hao Su. MVSNeRF: Fast generalizable radiance field reconstruction from multi-view stereo. In *Proceedings of the IEEE/CVF International Conference on Computer Vision*, pages 14124-14133. IEEE, 2021.

[22] Ian Goodfellow, Jean Pouget-Abadie, Mehdi Mirza, Bing Xu, David Warde-Farley, Sherjil Ozair, Aaron Courville, and Yoshua Bengio. Generative adversarial nets. In *Proceedings of the Advances in Neural Information Processing Systems*, pages 2672-2680. NeurIPS Foundation, 2014.

[23] Jonathan Ho, Ajay Jain, and Pieter Abbeel. Denoising diffusion probabilistic models. In *Proceedings of the Advances in Neural Information Processing Systems*, pages 6840-6851. NeurIPS Foundation, 2020.

[24] Yang Song, Jascha Sohl-Dickstein, Diederik P Kingma, Abhishek Kumar, Stefano Ermon, and Ben Poole. Score-based generative modeling through stochastic differential equations. In *Proceedings of the International Conference on Learning Representations*, 2021.

[25] Katja Schwarz, Yiyi Liao, Michael Niemeyer, and Andreas Geiger. GRAF: Generative radiance fields for 3D-aware image synthesis. In *Proceedings of the Advances in Neural Information Processing Systems*, pages 20154-20166. NeurIPS Foundation, 2020.

[26] Eric R. Chan, Marco Monteiro, Petr Kellnhofer, Jiajun Wu, and Gordon Wetzstein. pi-GAN: Periodic implicit generative adversarial networks for 3D-aware image synthesis. In *Proceedings of the IEEE/CVF Conference on Computer Vision and Pattern Recognition*, pages 5799-5809. IEEE, 2021.

[27] Nasir Mohammad Khalid, Tianhao Xie, Eugene Belilovsky, and Tiberiu Popa. CLIP-Mesh: Generating textured meshes from text using pretrained image-text models. In *Proceedings of the SIGGRAPH Asia*, pages 25:1-25:8. ACM, 2022.

[28] Ajay Jain, Ben Mildenhall, Jonathan T. Barron, Pieter Abbeel, and Ben Poole. Zero-shot text-guided object generation with Dream Fields. In *Proceedings of the IEEE/CVF Conference on Computer Vision and Pattern Recognition*, pages 867-876. IEEE, 2022.

[29] Yuan Zhou, Shilong Jin, Litao Hua, Wanjun Lv, Haoran Duan, and Jungong Han. ConsDreamer: Advancing multi-view consistency for zero-shot text-to-3D generation. *IEEE Transactions on Image Processing*, 35:4802-4815, 2026. doi: 10.1109/TIP.2026.3688156.

[30] Runxin Liu, Yang Chen, Yingwei Pan, Hongtao Xie, Yongdong Zhang, Ting Yao, and Tao Mei. HiFi3D: Improving text-to-3D with high-fidelity multi-view diffusion. *IEEE Transactions on Multimedia*, 28:6463-6475, 2026. doi: 10.1109/TMM.2026.3668607.

[31] Yiji Cheng, Fei Yin, Xiaoke Huang, Xintong Yu, Jiaxiang Liu, Shikun Feng, Yujiu Yang, and Yansong Tang. Efficient text-guided 3D-aware generation with score distillation on 3D distribution. *IEEE Transactions on Circuits and Systems for Video Technology*, 35(10):9865-9877, 2025. doi: 10.1109/TCSVT.2025.3559931.

[32] Haibo Yang, Yang Chen, Yingwei Pan, Ting Yao, Zhineng Chen, Zuxuan Wu, Yu-Gang Jiang, and Tao Mei. DreamMesh: Jointly manipulating and texturing triangle meshes for text-to-3D generation. In *Proceedings of the European Conference on Computer Vision*, pages 162-178. Springer, 2024.

[33] Yang Chen, Yingwei Pan, Haibo Yang, Ting Yao, and Tao Mei. VP3D: Unleashing 2D visual prompt for text-to-3D generation. In *Proceedings of the IEEE/CVF Conference on Computer Vision and Pattern Recognition*, pages 4896-4905. IEEE, 2024.

[34] U-Chae Jun, Jaeeun Ko, and Jiwoo Kang. UniCross3D: Unified cross-view and cross-domain diffusion for consistent single-image 3D generation. *Computer Graphics Forum*, page e70378, 2026. doi: 10.1111/cgf.70378.

[35] U-Chae Jun, Jaeeun Ko, and Jiwoo Kang. View-adaptive renderer for view-consistent 2D-to-3D generation. *Multimedia Systems*, 32(8):511, 2026. doi: 10.1007/s00530-026-02586-2.

[36] Tero Karras, Samuli Laine, and Timo Aila. A style-based generator architecture for generative adversarial networks. In *Proceedings of the IEEE/CVF Conference on Computer Vision and Pattern Recognition*, pages 4401-4410. IEEE, 2019.

[37] Tero Karras, Samuli Laine, Miika Aittala, Janne Hellsten, Jaakko Lehtinen, and Timo Aila. Analyzing and improving the image quality of StyleGAN. In *Proceedings of the IEEE/CVF Conference on Computer Vision and Pattern Recognition*, pages 8110-8119. IEEE, 2020.

[38] Andrew Brock, Jeff Donahue, and Karen Simonyan. Large scale GAN training for high fidelity natural image synthesis. In *Proceedings of the International Conference on Learning Representations*, 2019.

[39] Xiaoqiang Li, Yinxiang Luan, and Liangbo Chen. Semi-supervised GAN with similarity constraint for mode diversity. *Applied Intelligence*, 53(4):3933-3946, 2023. ISSN 1573-7497.

[40] Jie Gui, Zhenan Sun, Yonggang Wen, Dacheng Tao, and Jieping Ye. A review on generative adversarial networks: Algorithms, theory, and applications. *IEEE Transactions on Knowledge and Data Engineering*, 35(4):3313-3332, 2023.

[41] Zhendong Wang, Huangjie Zheng, Pengcheng He, Weizhu Chen, and Mingyuan Zhou. Diffusion-GAN: Training GANs with diffusion. In *Proceedings of the International Conference on Learning Representations*. ICLR, 2023.

[42] U-Chae Jun, Jaeeun Ko, and Jiwoo Kang. Generative adversarial diffusion. In *Proceedings of the IEEE/CVF International Conference on Computer Vision*, pages 16786-16796, 2025. doi: 10.1109/ICCV51701.2025.01559.

[43] Deepak Pathak, Philipp Krahenbuhl, Jeff Donahue, Trevor Darrell, and Alexei A. Efros. Context encoders: Feature learning by inpainting. In *Proceedings of the IEEE/CVF Conference on Computer Vision and Pattern Recognition*, pages 2536-2544. IEEE, 2016.

[44] Tim Salimans, Ian Goodfellow, Wojciech Zaremba, Vicki Cheung, Alec Radford, and Xi Chen. Improved techniques for training GANs. In *Proceedings of the Advances in Neural Information Processing Systems*. NeurIPS Foundation, 2016.

[45] Yuze He, Yushi Bai, Matthieu Lin, Wang Zhao, Yubin Hu, Jenny Sheng, Ran Yi, Juanzi Li, and Yong-Jin Liu. $T^3$Bench: Benchmarking current progress in text-to-3D generation. arXiv preprint arXiv:2310.02977, 2023.

[46] Matt Deitke, Dustin Schwenk, Jordi Salvador, Luca Weihs, Oscar Michel, Eli VanderBilt, Ludwig Schmidt, Kiana Ehsani, Aniruddha Kembhavi, and Ali Farhadi. Objaverse: A universe of annotated 3D objects. In *Proceedings of the IEEE/CVF Conference on Computer Vision and Pattern Recognition*, pages 13142-13153. IEEE, 2023.

[47] Martin Heusel, Hubert Ramsauer, Thomas Unterthiner, Bernhard Nessler, and Sepp Hochreiter. GANs trained by a two time-scale update rule converge to a local nash equilibrium. In *Proceedings of the Advances in Neural Information Processing Systems*. NeurIPS Foundation, 2017.

[48] Mohammad Asim, Christopher Wewer, Thomas Wimmer, Bernt Schiele, and Jan Eric Lenssen. MEt3R: Measuring multi-view consistency in generated images. In *Proceedings of the IEEE/CVF Conference on Computer Vision and Pattern Recognition*, pages 6034-6044. IEEE, 2025.

[49] Thomas Müller, Alex Evans, Christoph Schied, and Alexander Keller. Instant neural graphics primitives with a multiresolution hash encoding. *ACM Transactions on Graphics*, 41(4): 102:1-102:15, jul 2022.

[50] Jack Hessel, Ari Holtzman, Maxwell Forbes, Ronan Le Bras, and Yejin Choi. CLIPScore: A reference-free evaluation metric for image captioning. In *Proceedings of the Conference on Empirical Methods in Natural Language Processing*, pages 7514-7528. Association for Computational Linguistics, 2021. doi: 10.18653/v1/2021.emnlp-main.595.